\PassOptionsToPackage{table}{xcolor}
\documentclass{bytedance}
\usepackage{amsmath}
\usepackage{enumitem}
\setlist{leftmargin=*}
\usepackage{wrapfig}
\usepackage{array}
\usepackage{tabularx}
\usepackage{amssymb}
\usepackage{titletoc}
\usepackage{bbm}
\usepackage{siunitx,adjustbox}
\definecolor{tableOurs}{HTML}{EDF4FB}
\usepackage{algorithm}
\usepackage{algpseudocode}
\usepackage{fontawesome7}

\usepackage{listings}

\usepackage{upquote}

\lstdefinestyle{vlmprompt}{
  language={},
  basicstyle=\ttfamily\fontsize{8}{9}\selectfont,
  columns=fullflexible,
  keepspaces=true,
  breaklines=true,
  breakatwhitespace=true,
  breakindent=0pt,
  showstringspaces=false,
  upquote=true,
  numbers=none,
  frame=single,
  rulecolor=\color{black!35},
  backgroundcolor=\color{black!2},
  framerule=0.4pt,
  framesep=5pt,
  xleftmargin=6pt,
  xrightmargin=6pt,
  aboveskip=0pt,
  belowskip=0pt,
  captionpos=b,
  abovecaptionskip=6pt,
  belowcaptionskip=0pt,
  literate={×}{{$\times$}}1
}

\title{%
    \raisebox{\dimexpr0.5\fontcharht\font`F-0.5\height\relax}{%
        \includegraphics[height=1.5em]{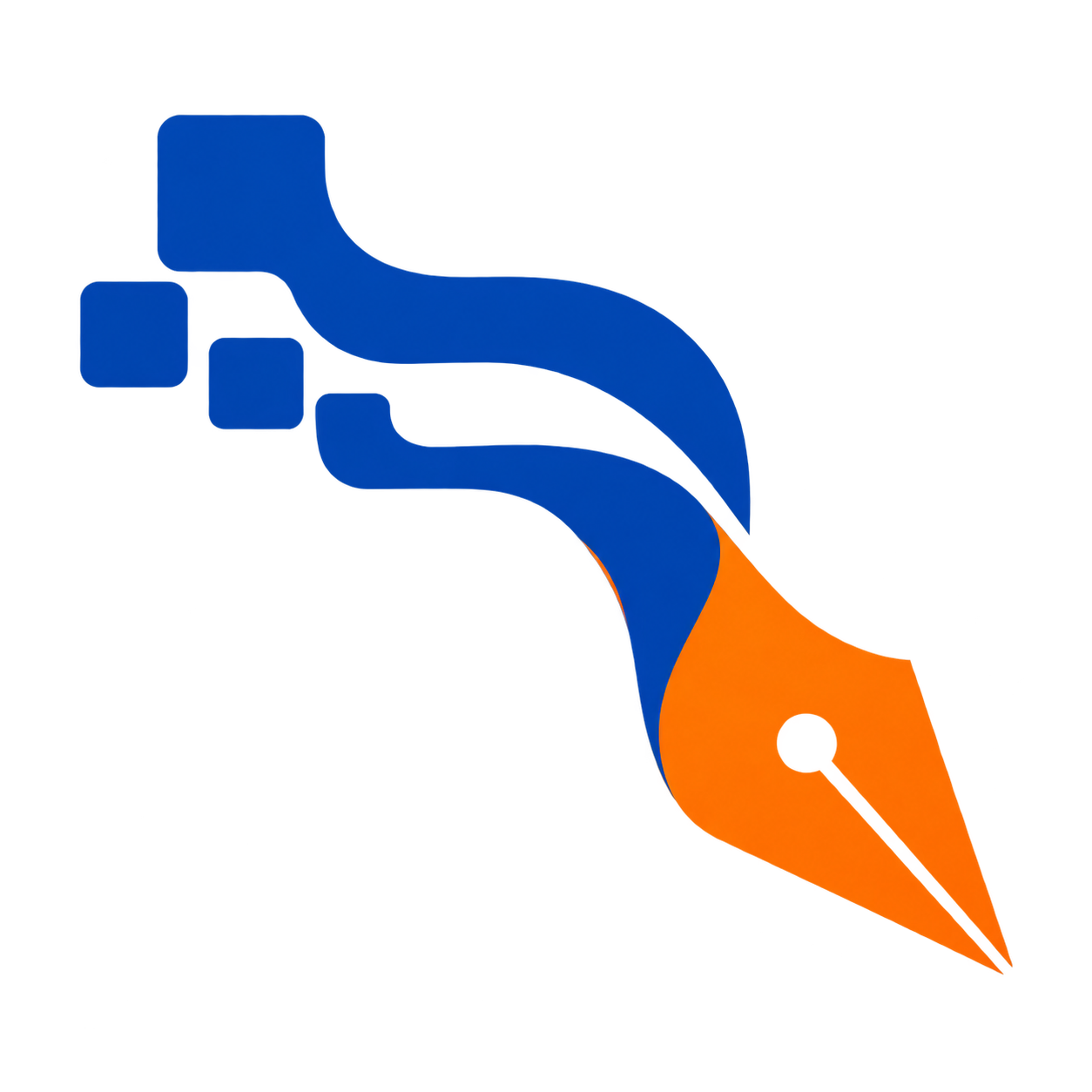}%
    }%
    \hspace{0.3em}%
    Flux Learns to Write
}

\author[1,4]{Onkar Susladkar}
\author[1]{Tushar Prakash}
\author[1]{Kiet A. Nguyen}
\author[1]{Adheesh Sunil Juvekar}
\author[1]{Tianjiao Yu}
\author[1]{Yifan Shen}
\author[2]{Sparsh Mittal}
\author[3]{Inderjit S Dhillon}
\author[4]{Xiaochen Zhao}
\author[1]{Ismini Lourentzou}

\affiliation[1]{University of Illinois Urbana-Champaign}
\affiliation[2]{Indian Institute of Technology, Roorkee}
\affiliation[3]{Google}
\affiliation[4]{ByteDance Inc.}

\checkdata[\faGlobe~Project Page]{\url{https://plan-lab.github.io/projects/FluxWrite/}}
\hypersetup{pdftitle={Flux Learns to Write},pdfauthor={\authorlist}}

\newcommand{\modelnamenc}{\textbf{UniFlux}}

\newcolumntype{L}{>{\raggedright\arraybackslash}X}

\abstract{%
Multimodal Diffusion Transformers (MM-DiTs) jointly attend to image and text tokens, introducing image-to-text feedback and implicit visually grounded semantics, making them promising for unified understanding and generation. However, existing approaches largely expose this capability only through pixel-level grounding and editing, while their reliance on full-sequence text denoising limits coherent long-range reasoning over jointly grounded visual and textual information. Moreover, weak cross-modal coupling limits visual feedback to textual reasoning, leading to semantic misalignment. We propose \modelnamenc{}, which adapts a pretrained MM-DiT for multimodal understanding using block-wise discrete flow matching, for long and coherent multimodal reasoning while preserving its generation prior. We further introduce X-GRPO, a cross-modal reinforcement-learning objective that couples separately normalized text- and image-side advantages through positive-gated multiplicative credit, assigning positive rollout credit only when both reasoning quality and image-regeneration fidelity exceed their respective group baselines. Across eleven understanding and generation benchmarks, UniFlux achieves strong performance, with leading results on multiple benchmarks among the evaluated unified models.
}

\begin{document}
\maketitle
\enlargethispage{\baselineskip}

\begingroup
\setlength{\intextsep}{9pt}
\begin{figure}[H]
  \centering
  \includegraphics[width=0.96\linewidth]{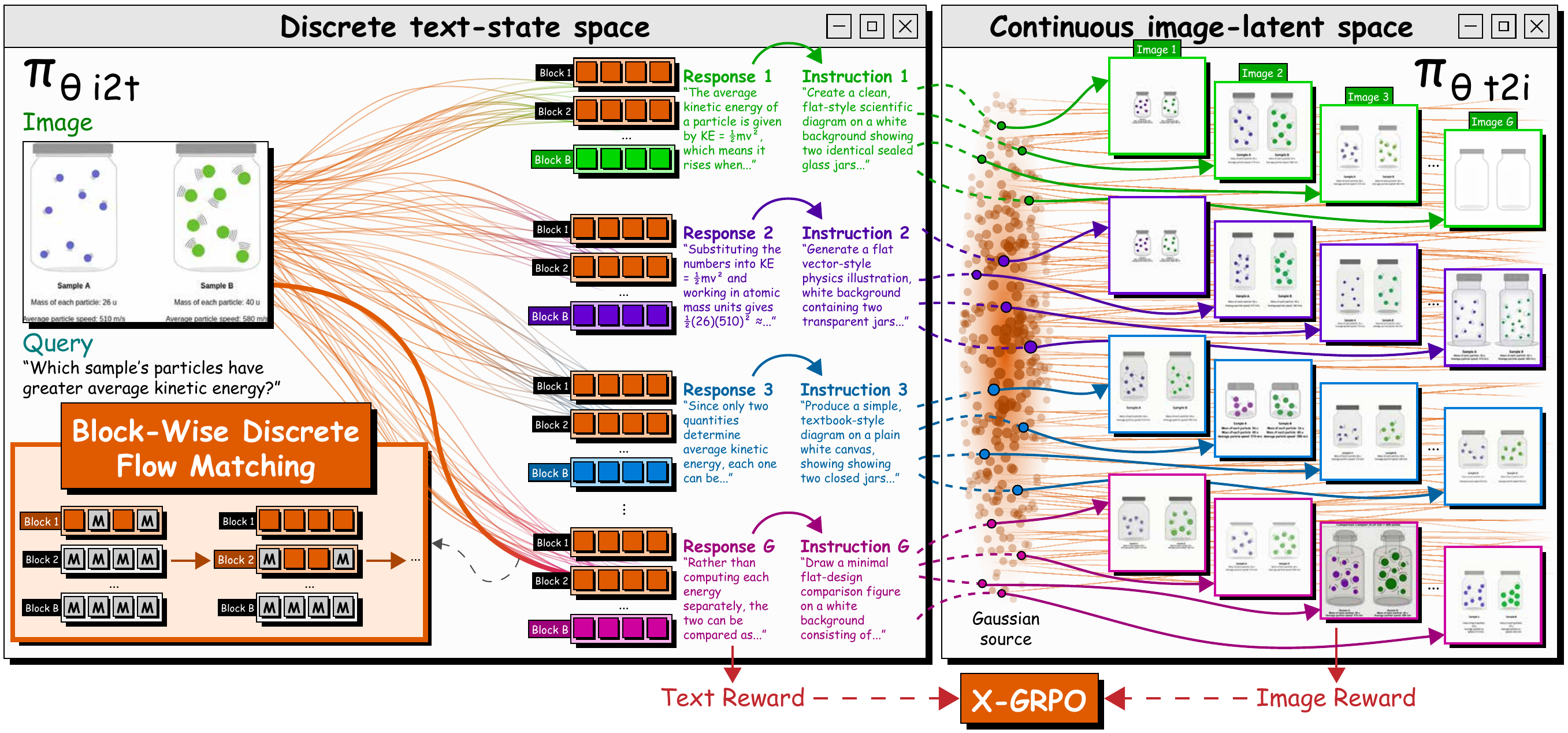}
  \vspace{-0.2cm}
 \caption{We propose UniFlux which transforms a pretrained image generator into a unified model with multimodal understanding and coherent reasoning. To further strengthen cross-modal grounding, multiple responses are converted into image-generation instructions, whose resulting images provide visual feedback to improve the underlying reasoning and semantic alignment.
}
  \label{fig:teaser}
\end{figure}
\endgroup

\clearpage
\newcommand{\FigIntro}
{\begin{wrapfigure}{r}{0.4\textwidth}
  \centering  
\includegraphics[width=\linewidth]{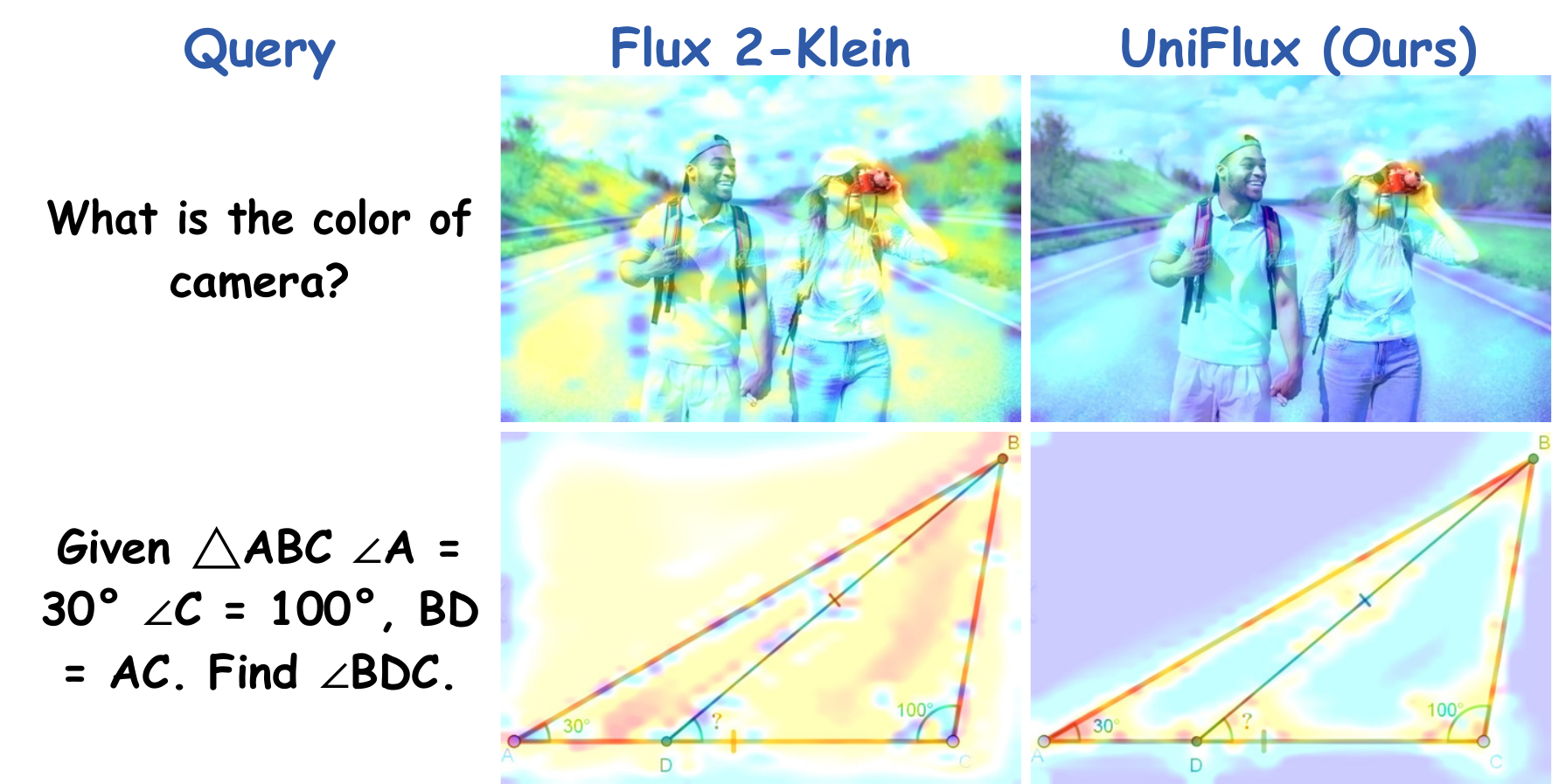}
  \caption{{Query-conditioned} attention maps for visual grounding.}\label{fig:qualitative_grounding} 
\end{wrapfigure}}

\newcommand{\FigMainArch}{
\begin{figure}[t]
    \centering
    \includegraphics[width=\linewidth]{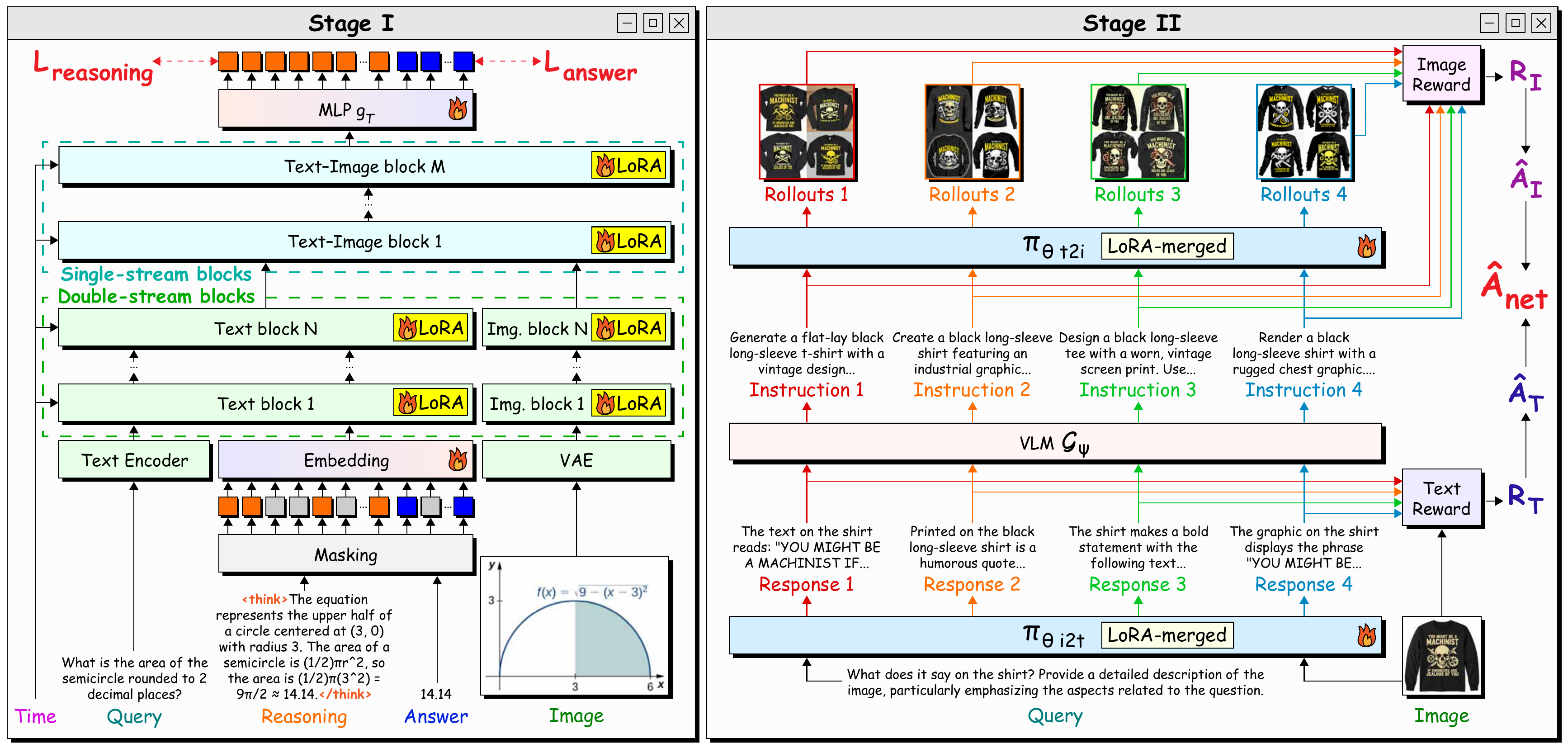}
    \caption{UniFlux overview. Stage~I adapts the pretrained MM-DiT text stream with LoRA and block-wise discrete flow matching, enabling causal reasoning while preserving image generation. Stage~II introduces X-GRPO, which samples text and image rollouts and couples their normalized rewards through a shared cross-modal advantage to jointly align understanding and generation.\looseness-1
}
    \label{fig:overview}
\end{figure}}

\newcommand{\FigAppendixMain}{
\begin{figure}[htbp]
    \centering
    \includegraphics[width=\linewidth, height=1\textheight, keepaspectratio]{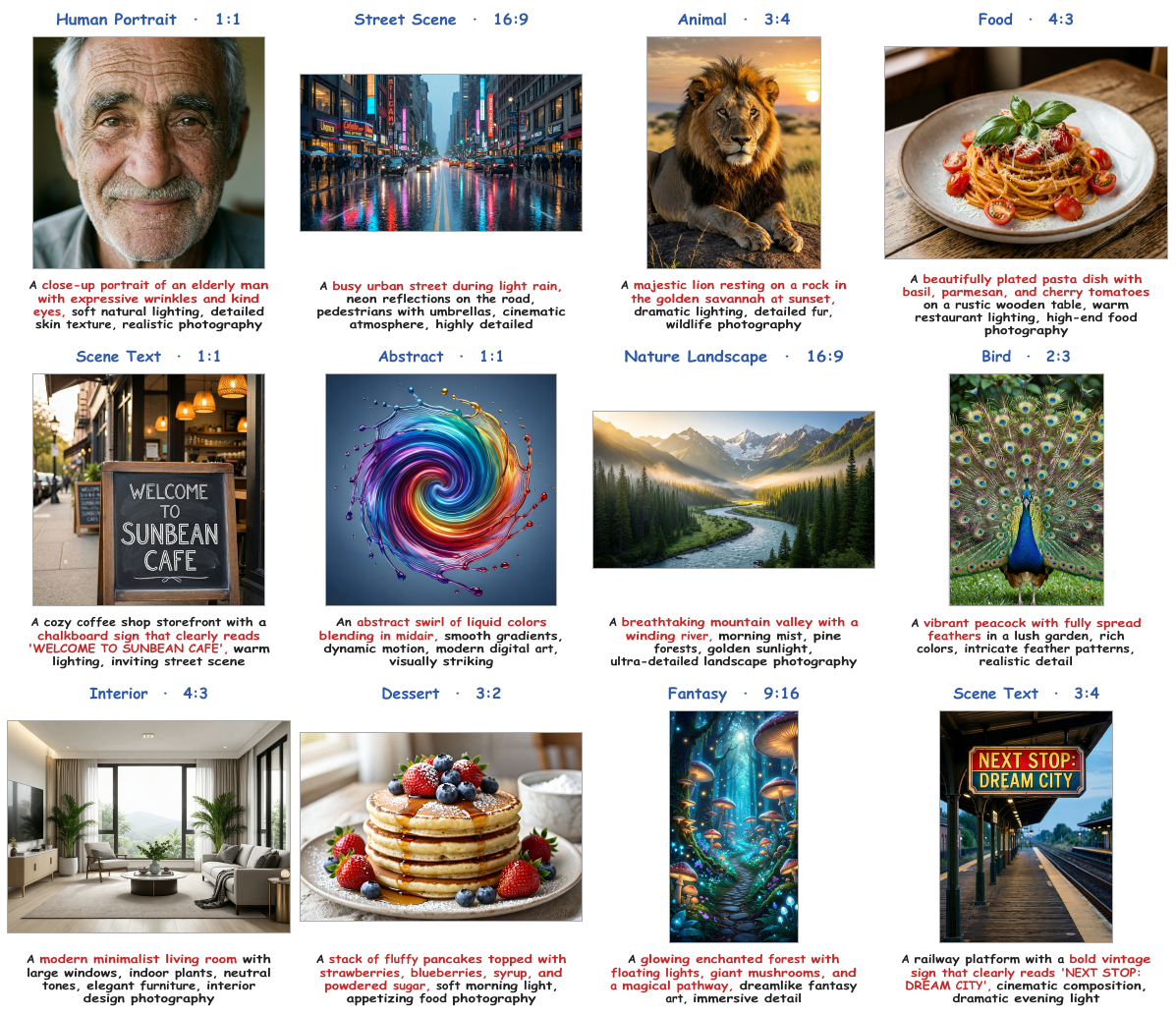}
    \caption{UniFlux Text-to-Image generation results with different aspect ratio.}
    \label{fig:ratios}
\end{figure}}

\newcommand{\FigAbl}{\begin{wrapfigure}{r}{0.6\textwidth}
  \centering
\includegraphics[width=\linewidth]{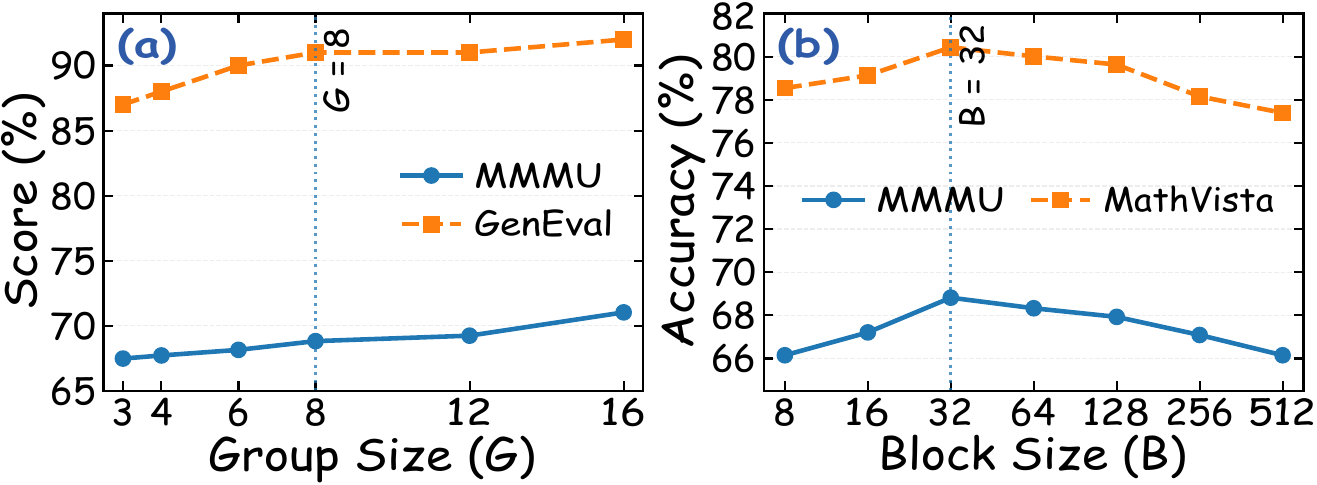}
  \caption{Ablation on X-GRPO group size and reasoning block size.}
  \label{fig:albation}
\end{wrapfigure}}

\newcommand{\FigUnderstand}{
\begin{figure*}[t]
    \centering
    \includegraphics[width=\textwidth]{assets_pdf/image_understanding.pdf}
    \caption{Qualitative comparison on fine-grained image understanding, where UniFlux captures more specific visual details than BAGEL and MammothModa2.}
    
    \label{fig:qual_understanding}
\end{figure*}
}

\newcommand{\FigAttenUnd}{%
\begin{wrapfigure}{r}{0.48\textwidth}
    \centering
    \includegraphics[width=\linewidth]{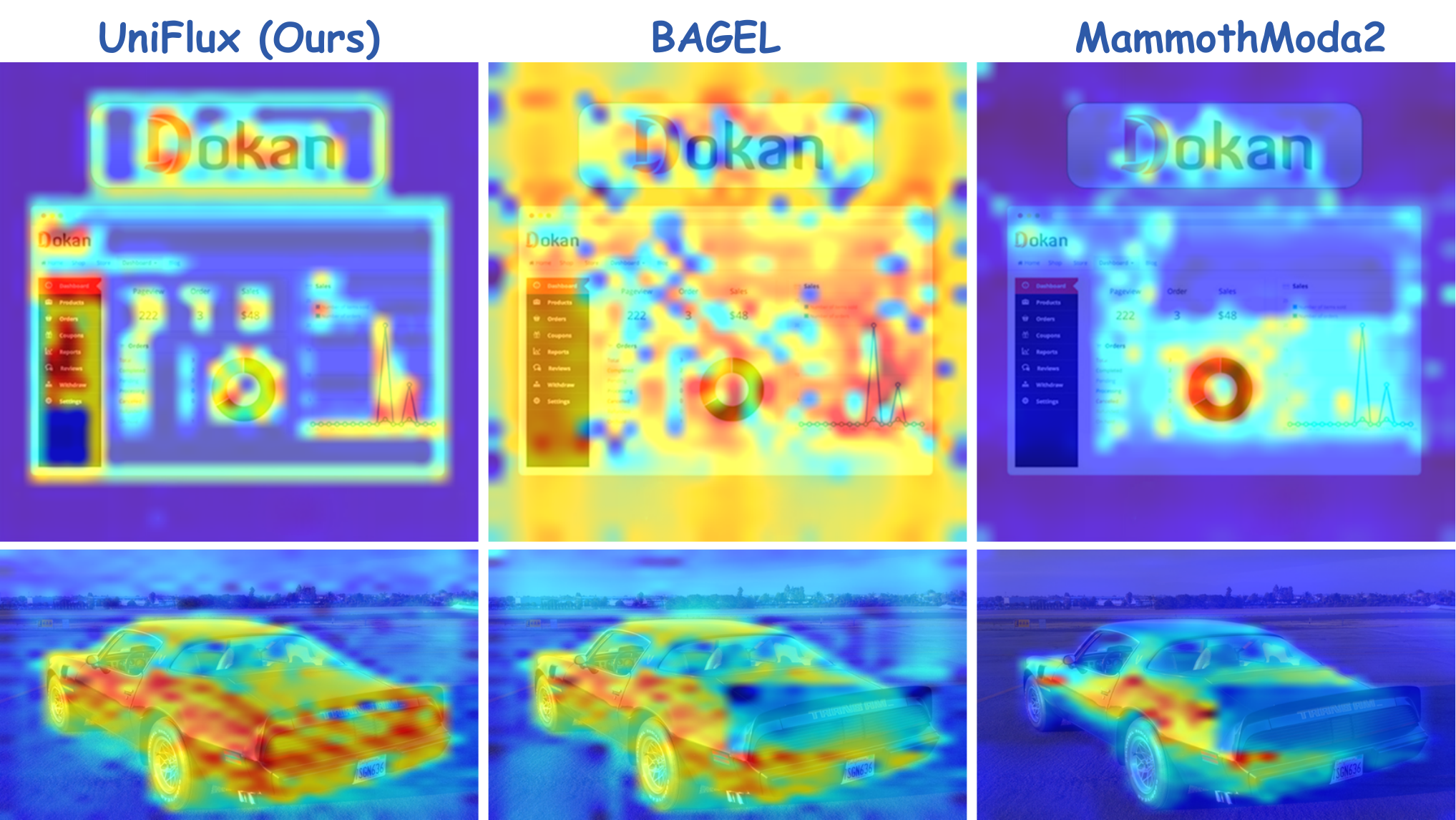}
    \caption{Qualitative visual grounding. Query-conditioned attention maps for UniFlux, BAGEL, and MammothModa2 on fine-grained image understanding.}
    \label{fig:attn_understand}
\end{wrapfigure}%
}

\newcommand{\FigCrossImage}{%
\begin{figure}[t]
    \centering
    \includegraphics[width=0.99\textwidth]{assets_pdf/cross_image_understanding.pdf}
    \caption{Qualitative cross-image understanding.
    UniFlux integrates complementary evidence across multiple images for recognition, chart reading, spatial grounding, counting, and reasoning. }
    \label{fig:cross_image_understanding}
\end{figure}%
}

\newcommand{\FigGeneration}{%
\begin{figure}[t!]
    \centering
    \includegraphics[width=\linewidth]{assets_pdf/generation1.pdf}
    \caption{Qualitative image-generation comparison.}
    \label{fig:qual_generation}
\end{figure}%
}

\newcommand{\Figtiit}{
\begin{figure}[H]
    \centering
    \includegraphics[trim=8.5bp 0bp 0bp 16.5bp,clip,width=\textwidth]{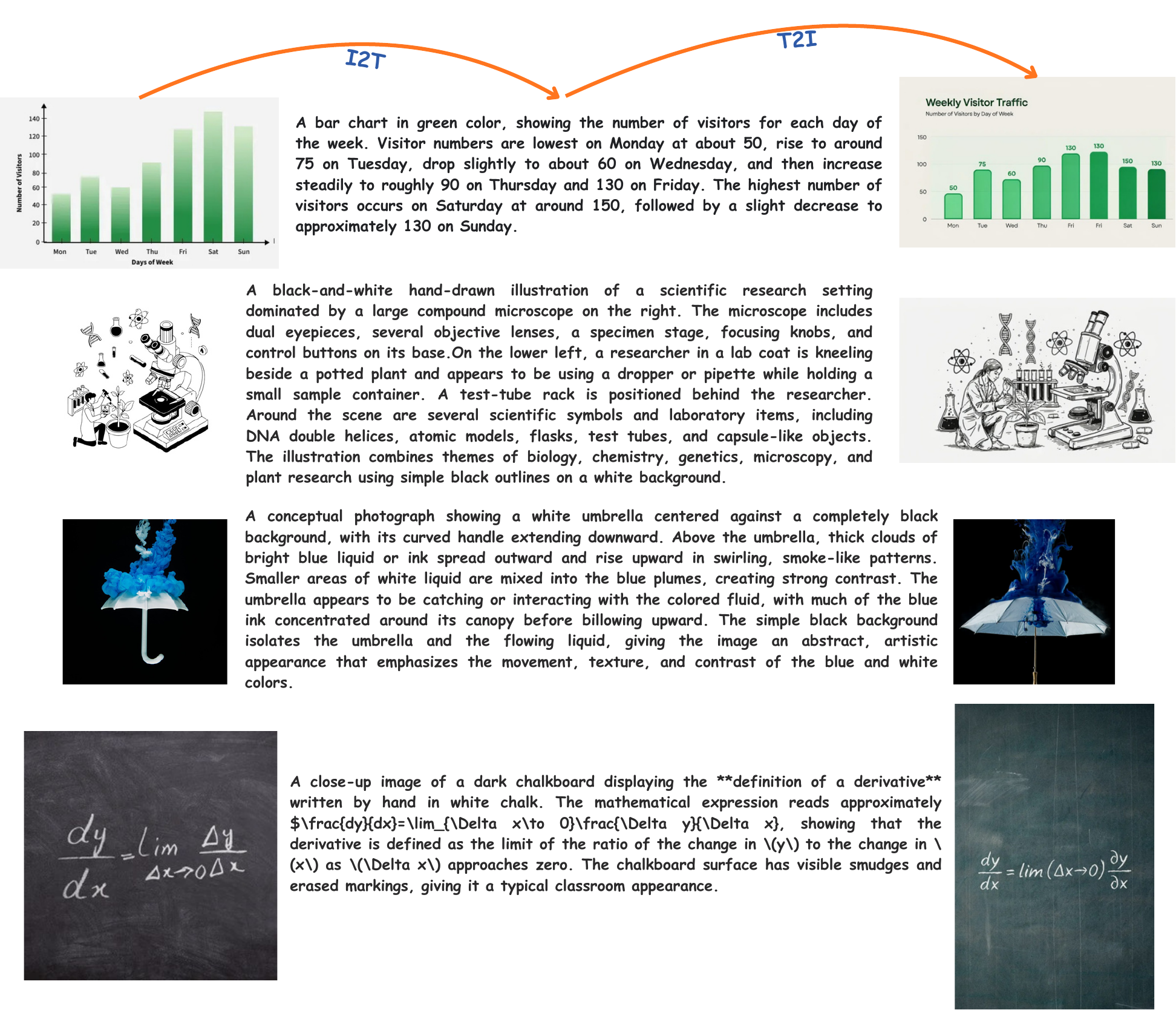}
    \caption{Qualitative image-to-text-to-image cycle consistency.
    From left to right, UniFlux first converts each source image
    into a detailed textual description through its image-to-text
    pathway and then uses this description to reconstruct the visual
    content through its text-to-image pathway. Across diverse visual
    domains, the reconstructed images preserve the dominant semantic
    content and global composition of the inputs, illustrating
    cross-modal semantic consistency rather than exact pixel-level
    reconstruction.}
    \label{fig:i2t_t2i_cycle}
\end{figure}
}

\newcommand{\TabMainUnd}{%
\begin{table*}[t]
\centering
\caption{Comparison on visual understanding and reasoning benchmarks.
AR: Autoregressive; Diff.: Diffusion; DD: Discrete Diffusion;
DFM: Discrete Flow Matching; FM: Flow Matching.
MME-P denotes the perception component of MME.
All metrics are higher-is-better ($\uparrow$).
Best scores are shown in bold.}
\label{tab:main_results}
\footnotesize
\setlength{\tabcolsep}{3pt}
\renewcommand{\arraystretch}{1.08}
\setlength{\aboverulesep}{0.25ex}
\setlength{\belowrulesep}{0.25ex}
\sisetup{detect-weight=true, mode=text}

\begin{adjustbox}{max width=\textwidth}
\begin{tabular}{
    @{} l c c c
    S[table-format=2.2]
    S[table-format=2.2]
    S[table-format=4.2]
    S[table-format=2.2]
    S[table-format=2.2]
    S[table-format=2.2] @{}
}
\toprule
\multirow{2}{*}{\textbf{Model}}
& \multirow{2}{*}{\shortstack{\textbf{Params}\\\textbf{(B)}}}
& \multicolumn{2}{c}{\textbf{Generation}}
& \multicolumn{1}{c}{\textbf{Captioning}}
& \multicolumn{3}{c}{\textbf{Visual Understanding}}
& \multicolumn{2}{c}{\textbf{Multimodal Reasoning}} \\
\cmidrule(lr){3-4}
\cmidrule(lr){5-5}
\cmidrule(lr){6-8}
\cmidrule(lr){9-10}
& & \textbf{Text} & \textbf{Image}
& {\textbf{COCO}}
& {\textbf{VQAv2}}
& {\textbf{MME-P}}
& {\textbf{GQA}}
& {\textbf{MMMU}}
& {\textbf{MathVista}} \\
\midrule

\multicolumn{10}{@{}l}{
    \textit{\color{black!65}Understanding-only models}
} \\

InternVL-2.0~\citep{chen2024expanding}
& 8 & AR & --
& {--} & {--} & 1648.10 & {--} & 61 & 39.22 \\

Qwen-VL~\citep{bai2023qwenvlversatilevisionlanguagemodel}
& 7 & AR & --
& {--} & 78.20 & 1487.50
& 57.50 & 35.90 & 30.17 \\

BLIP-3~\cite{xue2024xgenmm}
& 4
& AR
& --
& {50.11}
& {42.39}
& {1310.00}
& {45.67}
& {41.10}
& {39.60} \\

InternVL3-8B~\cite{zhu2025internvl3}
& 8
& AR
& --
& {70.69}
& {66.53}
& {\textbf{1748.00}}
& {51.22}
& {62.70}
& {71.60} \\

MiniCPM-o-4.5 (Instruct)~\cite{cui2026minicpmo45}
& 9
& AR
& --
& {69.34}
& {61.47}
& {1399.00}
& {59.52}
& {67.60}
& {80.10} \\

\midrule
\multicolumn{10}{@{}l}{
    \textit{\color{black!65}Unified understanding and generation models}
} \\

UniDisc~\citep{swerdlow2025unidisc}
& 1.4 & DD & DD
& 46.81 & 52.34 & 1000.76 & 53.11 & 49.08 & {--} \\

D-DiT (512)~\citep{li2025dualdiffusion}
& 2 & DD & Diff.
& 56.20 & 60.10 & 1124.70 & 59.20 & {--} & 17.44 \\

Muddit (1024)~\citep{shi2025muddit}
& 4 & DD & DD
& 60.22 & 65.66 & 941.0 & 53.48 & 51.11 & 69.28 \\

Show-O-2 (512)~\citep{xie2025showo2}
& 1.3 & AR & DD
& {--} & 69.40 & 1450.0 & 60.00 & 37.1 & 25.57 \\

BAGEL~\citep{deng2025bagel}
& 7+7 & AR & FM
& 67.32 & 74.32 & 1312.00 & 61.74 & 58.22 & 73.11 \\

MammothModa2~\citep{shen2025mammothmoda2}
& 8 + 3 + 2 & AR & FM
& 69.23 & 75.12 & 1444.0 & 64.23 & 59.09 & 81.18 \\

FUDOKI~\citep{wang2026fudoki}
& 1.7 & DFM & DFM
& 61.78 & 70.17 & 1212 & 57.66 & 34.4 & 38.01 \\

\midrule
\rowcolor{gray!12}
\textbf{\modelnamenc{}} (Flux 2-Klein)
& 9 & DFM & FM
& 73.33 & 76.78 & 1472 & 73.17 & 68.82 & 80.43 \\

\rowcolor{gray!12}
\textbf{\modelnamenc{}} (Flux 2-Dev)
& 32 & DFM & FM
& \bfseries 80.24
& \bfseries 82.18
& 1544.0
& \bfseries 79.09
& \bfseries 74.05
& \bfseries 84.56 \\

\bottomrule
\end{tabular}
\end{adjustbox}
\end{table*}%
}

\newcommand{\TabMultiImage}{%
\begin{wraptable}{r}{0.4\textwidth}
\vspace{-0.5cm}
\footnotesize
\setlength{\tabcolsep}{4pt}
\renewcommand{\arraystretch}{1.08}
\centering
    \caption{Multi-image understanding accuracy.}
    \label{tab:multiimage}
    
    \begin{tabularx}{\linewidth}{@{}Lcc@{}}
\toprule
\textbf{Model} &
\textbf{MUIRBench} &
\textbf{MMIU} \\
& \citep{wang2025muirbench} & \citep{meng2025mmiu} \\
\midrule
Muddit             & 29.27 & 30.33 \\
FUDOKI & 32.27 & 35.67 \\
BAGEL              & 37.67 & 40.19 \\
MammothModa2        & 39.82 & 42.29 \\

\midrule
\rowcolor{gray!12}
\modelnamenc{} (Flux 2-Klein)
                   & \textbf{50.19} & \textbf{55.01} \\
\bottomrule
\end{tabularx}
\end{wraptable}%
}

\newcommand{\TabGeneration}{%
\begin{wraptable}{r}{0.45\textwidth}
\vspace{-0.3cm}
\footnotesize
\setlength{\tabcolsep}{4pt}
\renewcommand{\arraystretch}{1.08}
\centering
    \caption{Text-to-image generation results.}
    \label{tab:generation_results}
    
    \begin{tabularx}{\linewidth}{@{}Lcc@{}}
\toprule
\textbf{Method} & \textbf{GenEval} & \textbf{DPGBench} \\
\midrule
Flux~2-Klein~\citep{flux2klein}     & 0.81 & 83.31 \\
DanceGRPO~\citep{xue2025dancegrpo}        & 0.82 & 82.38 \\
Flow-GRPO~\citep{liu2025flowgrpo}        & 0.89 & 85.56 \\
\midrule
Muddit~\citep{shi2025muddit}           & 0.67 & 80.09 \\
FUDOKI~\citep{wang2026fudoki} & 0.88 & 83.21 \\
BAGEL~\citep{deng2025bagel}            & 0.89 & 87.74 \\
MammothModa2~\citep{shen2025mammothmoda2}     & 0.88 & 87.53 \\
\midrule
\rowcolor{gray!12}
\modelnamenc{} (Flux~2-Klein)
                 & \textbf{0.91} & \textbf{90.08} \\
\bottomrule
\end{tabularx}
\end{wraptable}%
}

\newcommand{\TabAblation}{%
\begin{wraptable}{r}{0.48\textwidth}
\vspace{-0.3cm}
\footnotesize
\centering
\caption{
{UniFlux Ablation.}
}
\label{tab:ablation}
\setlength{\tabcolsep}{4pt}
\renewcommand{\arraystretch}{1.08}
\begin{tabularx}{\linewidth}{@{}Lcc@{}}
\toprule
\textbf{Configuration} &
\textbf{MMMU} $\uparrow$ &
\textbf{GenEval} $\uparrow$ \\
\midrule
\multicolumn{3}{l}{\textit{\color{black!65}Core Components}} \\
w/o X-GRPO
& 62.03 & 0.79 \\
Understanding-only: $\mathcal{J}_T$
& 66.54 & 0.85 \\
only: $\mathcal{J}_T$ signed advantages & 64.02 &0.83 \\
Additive: $\widehat A_T+\lambda\widehat A_I$
& 64.03 & 0.86 \\
Signed product: $\widehat A_T \cdot \widehat A_I$
& 63.12 & 0.82 \\
Normalized: $\mathcal{N}(R_T+\lambda R_I)$
& 64.01 & 0.83 \\
Image-only: $\mathcal{J}_I$
& 63.22 & 0.85 \\
w/o Thinking
& 64.12 & 0.84 \\
w/o Block Diffusion
& 65.37 & 0.84 \\
$\mathcal{G}_{\psi}(\mathbf{q},\widehat{\mathbf{y}}^{(i)})$
& 66.88 & 0.88 \\
\midrule
\multicolumn{3}{l}{
{\textit{\color{black!65}Generation Reward}}} \\
HPSv3~\citep{ma2025hpsv3} & 66.88 & 0.86 \\
HPSv3 + SigLIP~\citep{zhai2023sigmoid} & 67.59 & 0.88 \\
HPSv3 + SigLIP + VLM & 68.82 & 0.91 \\
\midrule
\rowcolor{gray!12}
\textbf{\modelnamenc{} (Flux 2-Klein)}
& \textbf{68.82} & \textbf{0.91} \\
\bottomrule
\end{tabularx}
\end{wraptable}%
}

\section{Introduction}

Multimodal Diffusion Transformers (MM-DiTs)~\citep{esser2024scaling,flux2klein} have emerged as a prominent architecture for high-fidelity image generation, extending conventional Diffusion Transformers (DiTs) through joint modeling of text and image representations. In particular, several text-conditioned DiTs~\citep{chen2024pixart,li2024hunyuan} employ a one-way conditioning paradigm, where fixed text representations guide evolving image latents but receive no visual feedback. This asymmetry prevents the textual representation from adapting to the evolving visual state, weakening fine-grained alignment between words and the visual objects and attributes formed during generation~\citep{shin2025exploring}.

MM-DiTs fundamentally modify this interaction by jointly processing image and text tokens. Their unified attention allows textual states to guide visual synthesis while simultaneously receiving information from the evolving image latents, introducing an explicit image-to-text feedback pathway at each denoising step. This bidirectional exchange suggests that pretrained MM-DiTs already contain an implicit form of visual understanding, even though this information is typically exposed only through generated pixels, attention or saliency maps, and editing behavior~\citep{helbling2025concept,ma2025x2i}. Combined with their native capacity for high-fidelity image synthesis, this makes MM-DiTs a particularly promising foundation for unified multimodal models, where the same backbone can both interpret visual content and generate images from its semantic representations.

Recent unified multimodal approaches generally follow three directions. \citep{sun2024emu,chameleonteam2024chameleon} models both text and images autoregressively, which leads to high generation cost for long visual sequences. \citep{wu2025omnigen2,shen2025mammothmoda2,deng2025bagel} combine autoregressive language modeling with diffusion-based image generation, but still optimize the two modalities with different objectives. \citep{swerdlow2025unidisc,yang2026mmada} uses diffusion or flow modeling across both modalities, avoiding cross-modal objective conflict.
Despite these advances, existing unified models still exhibit several key limitations. \textbf{(1)} The visual-semantic information learned inside MM-DiTs remains largely implicit and is rarely verbalized directly~\citep{li2025dualdiffusion,shi2025muddit}, limiting their use as unified understanding and generation models. 
\textbf{(2)} Existing diffusion/flow-based unified methods rely on full-sequence denoising, which weakens causal language modeling, constrains output length, and offers no explicit mechanism for incrementally building a stable reasoning trajectory~\citep{arriola2025block}. This is particularly limiting for multimodal reasoning, where the model must progressively accumulate visual evidence and maintain coherent intermediate decisions. \textbf{(3)} Stronger language-visual generation alone does not ensure semantic alignment, causing reasoning and generation to diverge. Existing  methods either optimize image generation with visual rewards~\citep{xue2025dancegrpo,liu2025flowgrpo,he2025tempflow}, treat understanding and generation as separate tasks~\citep{yang2026mmada}, or use staged reconstruction objectives~\citep{bahng2025cycle}. Consequently, visual fidelity is rarely credited back to the textual response, allowing answers to be linguistically plausible yet visually incomplete, or visually faithful yet unresponsive to the prompt.\looseness-1 

\FigIntro

We propose \modelnamenc{}, a unified framework that extends the text stream of a pretrained MM-DiT for coherent, long-form multimodal reasoning while preserving high-fidelity image generation. In Stage~I, parameter-efficient adaptation with block-wise discrete flow matching (DFM) over textual answer representations transforms the text stream into an image-grounded reasoning pathway. Tokens are refined in parallel within each block, conditioned on previously completed blocks, enabling causal progression, stable context reuse, and variable-length reasoning. In Stage~II, \textbf{X-GRPO} jointly aligns understanding and generation under a shared multimodal policy. By coupling language-side and image-side rewards through a shared cross-modal advantage, X-GRPO assigns downstream visual feedback to the textual decisions that produced it, encouraging cycle-consistent semantic alignment and jointly optimising both capabilities.
As shown in Figure~\ref{fig:qualitative_grounding}, pretrained MM-DiTs (Flux 2-Klein)~\citep{flux2klein} attend diffusely, while \modelnamenc{} focuses on query-relevant evidence, enabling more precise and spatially grounded reasoning.
We summarize our main contributions as follows:

    1. We propose \textbf{\modelnamenc{}}, a two-stage framework that repurposes the text stream of a pretrained MM-DiT for unified multimodal understanding and generation. It turns the model's implicit visual-semantic representations into an explicit language reasoning pathway while preserving the native image-generation process, enabling both capabilities within a shared multimodal backbone.

    2. We develop \textbf{block-wise discrete flow matching} for language generation within MM-DiTs, refining tokens in parallel within each block while conditioning on completed blocks to combine diffusion-style generation with causal progression, reusable context, and variable-length reasoning.

    3. We introduce \textbf{X-GRPO}, a cross-modal reinforcement-learning objective that jointly aligns understanding and generation under a shared policy. By coupling language-side and image-side rewards through a shared cross-modal advantage, X-GRPO feeds visual feedback back into the textual decisions that produced it, promoting stronger semantic consistency across both modalities.

   4. Across eleven understanding and generation benchmarks,
\modelnamenc{} achieves leading results on multiple tasks. The 32B
variant leads all evaluated models on five of the six visual understanding and reasoning benchmarks, reaching 74.05 on MMMU and 84.56 on
MathVista. The 9B variant improves MMMU by 16.47\% over
MammothModa2~\citep{shen2025mammothmoda2} and surpasses
MiniCPM-o-4.5 (Instruct), the strongest understanding-only baseline
on both reasoning benchmarks, by 1.22 points on MMMU and 0.33 points
on MathVista.
\modelnamenc{} achieves a 12.35\% relative gain over
FLUX.2-Klein~\citep{flux2klein} on GenEval~\citep{ghosh2023geneval}.

\section{Related Work}
\textbf{Unified Models for Generation and Understanding.}
Unified multimodal models broadly fall into three categories based on their generation objectives. Autoregressive models~\citep{chameleonteam2024chameleon,liu2024lwm,wang2024emu3,chen2025januspro} 
represent both modalities as discrete tokens and decode them causally,  incurring a high cost for long visual sequences. Hybrid approaches combine autoregressive language modeling with diffusion or flow-based image generation~\citep{xie2024showo,xie2025showo2,zhou2024transfusion,deng2025bagel,shen2025mammothmoda2,ma2024janusflow,zhao2024monoformer}, 
improving visual efficiency but optimizing distinct objectives across modalities.
A third line unifies understanding and generation through diffusion or flow modeling. D-DiT combines continuous image flow with discrete text diffusion~\citep{li2025dualdiffusion}, while UniDisc, Muddit, MMaDa, and FUDOKI explore discrete diffusion or flow across modalities~\citep{swerdlow2025unidisc,shi2025muddit,yang2026mmada,wang2026fudoki}. However, these methods rely on full-sequence text denoising rather than causally structured long-form generation.

\textbf{Reward Optimization for Generative Models.}
Preference alignment in language models has progressed from PPO-based RLHF~\citep{ouyang2022instructgpt,schulman2017ppo} to simpler objectives, such as DPO~\citep{rafailov2023dpo} and value-free methods like GRPO~\citep{shao2024grpo,guo2025deepseekr1}. These ideas have been extended to visual generation through diffusion-policy optimization~\citep{black2023ddpo,fan2023dpok}, differentiable rewards~\citep{xu2023imagereward}, and preference learning~\citep{wallace2024diffusiondpo}. More recently, GRPO-style methods have been adapted to autoregressive, diffusion, and flow-matching image generators~\citep{xue2025dancegrpo,liu2025flowgrpo,wang2025prefgrpo,zheng2025sagegrpo,duan2025gotr1,yuan2025argrpo,luo2025maskgrpo,tong2025dpovsgrpo}. T2I-R1 jointly optimizes textual planning and image generation through image-side rewards~\citep{jiang2025t2ir1}. Most recently, unified methods couple understanding and generation through reconstruction or shared rewards~\citep{yan2026unified, liu2026unigrpo, zhang2026actor}, but provide only coarse, largely terminal feedback with limited modality-specific credit assignment. 

\section{\modelnamenc{}} \label{sec:method}
\FigMainArch

\subsection{Background}

\textbf{Implicit Multimodal Understanding in MM-DiT.}  
Conventional DiT models use text ($\mathbf{q}$) to guide image denoising but receive no feedback from the evolving image latents ($\mathbf{z}_t$). MM-DiT instead maintains image and text as interacting internal states, initialized as $\mathbf{H}_I^0=P_I(\mathbf{z}_t)$ and $\mathbf{H}_T^0=P_T(\mathcal{E}(\mathbf{q}))$. Here, $P_I(\cdot)$ and $P_T(\cdot)$ denote the image and text token projections, respectively, while $\mathcal{E}(\mathbf{q})$ denotes the embedding of the text tokens. Each MM-DiT block jointly processes both streams, allowing image tokens to attend to text tokens and text tokens to attend back to image tokens:
\[
\resizebox{\linewidth}{!}{$
\displaystyle
\mathbf{H}_I^{\ell+1}
=\mathrm{Attn}_I\!\left(\mathbf{H}_I^\ell,[\mathbf{H}_I^\ell;\mathbf{H}_T^\ell]\right),
\qquad
\mathbf{H}_T^{\ell+1}
=\mathrm{Attn}_T\!\left(\mathbf{H}_T^\ell,[\mathbf{H}_I^\ell;\mathbf{H}_T^\ell]\right),
\qquad
\hat{\mathbf{v}}_I=g_I(\mathbf{H}_I^L),
\quad \ell=0,\ldots,L-1
$}
\]
where $g_I$ is the MM-DiT's native continuous flow-matching head for image generation and decodes only the image stream after $L$ layers, leaving $\mathbf{H}_T^{\ell+1}$ without an explicit output head. However, as the text stream is repeatedly conditioned on the evolving visual representation, it naturally accumulates visually grounded semantic information~\citep{shin2025exploring}.

\textbf{Block-Wise Language Generation.}
Block diffusion interpolates between autoregressive and diffusion language modeling by generating blocks sequentially while refining each block's tokens in parallel~\citep{arriola2025block}. For a response $\mathbf{y}=[\mathbf{y}^{1},\ldots,\mathbf{y}^{B}]$, its distribution factorizes as
$
p_{\theta}(\mathbf{y}\mid \mathbf{x})
=
\prod\nolimits_{b=1}^{B}
p_{\theta}\!\left(\mathbf{y}^{b}\mid \mathbf{y}^{<b},\mathbf{x}\right)
$, across $B$ blocks.
Here, $\mathbf{x}$ denotes the multimodal context, and each block conditional is modeled through discrete denoising. Prior blocks remain fixed as causal context, while tokens in the current block are refined bidirectionally. This combines stable left-to-right progression with parallel within-block refinement, supporting coherent long-form reasoning and variable-length generation.
\subsection{Architecture of \modelnamenc{}}

\modelnamenc{} transforms a pretrained MM-DiT into a unified multimodal model for both understanding and generation while preserving its strong image-synthesis capabilities. As illustrated in Figure~\ref{fig:overview}, \modelnamenc{} follows a two-stage training framework. Stage~I adapts the pretrained MM-DiT for image-grounded understanding by directly supervising the extended text stream using a Block-Wise Discrete Flow Matching (DFM) objective. Stage~II jointly aligns understanding and generation through a cross-modal reinforcement learning objective that couples rewards across both modalities. 

\vspace{1pt}
\textbf{Stage I: Multimodal Understanding Alignment}

\noindent A pretrained MM-DiT already learns image-grounded textual representations through image-to-text joint attention. However,  these representations serve only as internal conditioning states up to several blocks and are not parameterized to predict language tokens. This provides a natural pathway for multimodal understanding without introducing a separate autoregressive decoder. 

\textbf{Extending the text stream for multimodal understanding.} We extend and propagate the text stream from the N dual stream blocks into M single text-image stream blocks through the full MM-DiT backbone and introduce  a vocabulary MLP projection head $g_T$ at its output, mapping the final text-stream representations to vocabulary logits for language prediction. 
To preserve the pretrained multimodal and image-generation priors, we adapt the all MM-DiT layers using low-rank adapters (LoRA)~\citep{hu2022lora}, while jointly optimizing the answer-token embedding $E$ and $g_T$. Here, $E$ denotes the trainable answer-token embedding, while $\mathcal{E}$ denotes the frozen query encoder.
Formally, given an image-query-answer triplet $(\mathbf{I},\mathbf{q},\mathbf{y}) \sim\mathcal{D}$, the native image stream of MM-DiT produces visual tokens $\mathbf{x}_I$, while the frozen text encoder maps the query to $\mathbf{x}_q$. The target response \(\mathbf{y}=[\mathbf{r};\mathbf{a}]\) contains a coherent reasoning trace $\mathbf{r}$ followed by the final answer $\mathbf{a}$.

\textbf{Training using block-wise DFM for coherent reasoning.} As long-form reasoning must progressively accumulate visual evidence and remain consistent with earlier decisions, jointly denoising the entire response provides an unsuitable fixed-length, non-causal generation process. Hence, we partition the response $\mathbf{y}$ into $B$ blocks, $\mathbf{y}=[\mathbf{y}^{1},\ldots,\mathbf{y}^{B}]$, and model it autoregressively across blocks while applying DFM within each block.
This preserves stable causal context across all blocks and parallel refinement within each block. During training, the block $b$ is corrupted at $\tau\sim\mathcal{U}(0,1)$, while preceding blocks $\mathbf{y}^{<b}$ remain clean. Each token in block $\mathbf{y}^{b}$ is retained with probability \(1-\tau\) and otherwise replaced by \texttt{[MASK]}, producing the corrupted block $\tilde{\mathbf{y}}_{\tau}^{\,b}$. The 
text input is
\(\mathbf{x}_T=[\mathbf{x}_q;E(\mathbf{y}^{<b});E(\tilde{\mathbf{y}}_\tau^{\,b})]\).
We inject \(t=\tau\) through the native MM-DiT conditioning module, allowing the noised block to attend to the visual tokens, query, and prior reasoning blocks. 
Finally, the projection head $g_T(\mathbf{H}_{T,b}^{L})$ decodes the current block's final hidden states.

\textbf{Stage I training objective.} Let $\theta$ represent the trainable parameter of LoRA, $g_T$ and $E$. Using the clean-token parameterization of discrete flow matching, the model learns the reverse categorical flow by predicting the target tokens from their intermediate corrupted state:
\begin{equation}
\mathcal{L}_{\mathrm{Stage\text{-}I}}
=
\mathbb{E}_{\tau,\,(\mathbf{I},\mathbf{q},\mathbf{y}),\,
\tilde{\mathbf{y}}_{\tau}}
\left[
\sum\nolimits_{b=1}^{B}
\sum\nolimits_{i:\,\tilde{y}_{\tau,i}^{\,b}=\texttt{[MASK]}}
-\log p_\theta
\left(
y_i^{b}
\mid
\tilde{\mathbf{y}}_{\tau}^{\,b},
\mathbf{y}^{<b},
\mathbf{q},
\mathbf{I},
\tau
\right)
\right].
\label{eq:stage1loss}
\end{equation}

Here, the inner sum $\sum_{i:,\tilde{y}_{\tau,i}^{\,b}=\texttt{[MASK]}}$ is taken only over masked positions in block $b$, and $y_i^{b}$ denotes the corresponding clean target token at position $i$. Since $\mathbf{y}=[\mathbf{r};\mathbf{a}]$, the objective supervises masked tokens across both the reasoning trace and final answer. During inference, each block starts masked and is refined from $\tau=1$ to $0$ with prior blocks as causal context. This enables coherent variable-length reasoning while preserving the image-generation pathway. The block-causal attention mask, discrete transition rates, and consistency analysis are detailed in Appendix~\ref{sec:blockwise_attention}.

\vspace{1pt}
\textbf{Stage II: Cross-Modal Reinforcement Learning}

Stage I supervises reference reasoning--answer sequences through token reconstruction. However, this objective does not directly evaluate the correctness and visual grounding of the model's own sampled responses. In Stage~II, we introduce \textbf{X-GRPO}, a cross-modal reinforcement learning method that jointly aligns multimodal understanding and image generation through a shared policy.
Rather than optimizing text and image rewards independently, X-GRPO couples both modalities through a shared cross-modal advantage, thereby encouraging cycle-consistent semantic alignment across the entire multimodal generation process.

\textbf{Generation as complementary grounding feedback.}
The main intuition of \textbf{X-GRPO} is a consistency principle where if a reasoning trace truly captures the visual content of the input image, then an instruction derived from that trace should let the model \emph{regenerate} an image faithful to the original. Faithful regeneration is thus evidence that the reasoning is visually grounded, which is hard to satisfy with fluent but ungrounded language. Concretely, from each sampled response, we form an image-generation instruction with a VLM instruction generator $\mathcal{G}_\psi$, regenerate candidate images through the model's own generation pathway, and judge the fidelity of the generated image.

Formally, we initialize the policy $\pi_\theta$ from the Stage-I and keep a frozen reference $\pi_{\mathrm{ref}}$ and a sampling policy $\pi_{\theta_{\mathrm{old}}}$. For a query-image pair $(\mathbf{q},\mathbf{I})\sim\mathcal{D}$, the understanding pathway samples a group of $G_T$ responses $\{\widehat{\mathbf{y}}^{(i)}\}_{i=1}^{G_T}$, each containing a reasoning trace and a final answer. Let $a^\star$ denote the reference answer. A VLM judge scores them, $R_T^{(i)}\!=\!\mathcal{J}^{T}_\psi(\mathbf{q},\mathbf{I},\widehat{\mathbf{y}}^{(i)},a^\star)$. Each response is turned into an instruction $\mathbf{X}^{(i)}\!=\!\mathcal{G}_\psi(\mathbf{q},\mathbf{I},\widehat{\mathbf{y}}^{(i)})$, from which the generation pathway samples $G_I$ images $\{\widehat{\mathbf{I}}^{(i,j)}\}_{j=1}^{G_I}$ that a second judge rates for faithfulness to the original image, $R_I^{(i,j)}\!=\!\mathcal{J}^{I}_\psi(\mathbf{I},\widehat{\mathbf{I}}^{(i,j)},\mathbf{X}^{(i)})$. 
The complete language- and image-side reward formulations and VLM judge prompts are provided in Appendix~\ref{sec:reward_functions}. 
The subscripts $T$ and $I$ index the text and image pathways; they are modality labels, while bold symbols denote token sequences or image states. We apply GRPO normalization by subtracting the group mean and dividing by the population standard deviation plus $\delta=10^{-8}$. For each input $(\mathbf{q},\mathbf{I})$, text statistics are computed over its $G_T$ responses, and image statistics over all $G_TG_I$ generated images.

We use positive-gated multiplicative coupling to assign positive
credit only when both modality-specific rewards exceed their
respective group means:
\begin{equation}
\widehat A_{\mathrm{net}}^{(i,j)}
=
\operatorname{sg}\!\left(
[\widehat A_T^{(i)}]_+
\cdot
[\widehat A_I^{(i,j)}]_+
\right),
\qquad [x]_+ = \max(x,0).
\label{eq:joint_advantage}
\end{equation}
This multiplicative weight is positive only when both advantages are positive and vanishes whenever either is nonpositive.
Unlike the signed product, this weight is zero whenever either
advantage is nonpositive, preventing positive reinforcement of
jointly below-average pairs.  
Appendix~\ref{app:dual_grpo_advantage} establishes the sign consistency of this
coupling, including its response-level averaged form.\looseness-1

\textbf{Stage II (X-GRPO) training objective.}
We optimize both pathways using the PPO clipped surrogate
$\ell(\rho,\widehat A)\!=\!
\min(\rho\widehat A,
\operatorname{clip}(\rho,1-\epsilon,1+\epsilon)\widehat A)$ following \cite{xue2025dancegrpo}.
For the understanding pathway, we use the text-policy surrogate
ratio $\rho_T^{(i)}\!=\!
\pi_{\theta,\mathrm{i2t}}(\xi_T^{(i)} \mid \mathbf{I},\mathbf{q}) \big/
\pi_{\theta_{\mathrm{old}},\mathrm{i2t}}(\xi_T^{(i)} \mid \mathbf{I},\mathbf{q})$, where $\xi_T^{(i)}$ denotes the blockwise recorded text rollout. For the generation pathway, we use the likelihood ratio
$\rho_I^{(i,j)}\!=\!
\pi_{\theta,\mathrm{t2i}}(\xi_I^{(i,j)}\mid \mathbf{X}^{(i)})/
\pi_{\theta_{\mathrm{old}},\mathrm{t2i}}(\xi_I^{(i,j)}\mid \mathbf{X}^{(i)})$,
where $\xi_I^{(i,j)}$ is the $j$-th image rollout conditioned
on the instruction $\mathbf{X}^{(i)}$ derived from response $i$. 
The image likelihood is computed from the recorded stochastic
transition densities. Both policies are evaluated on identical
recorded states, targets, and conditioning inputs, with text
scores and image log-likelihoods computed without length
normalization.
Text rollouts are generated using $\tau$-leaping for the
block-wise discrete flow~\citep{gat2024discrete}.
With rollouts sampled under $\pi_{\theta_{\mathrm{old}}}$,
the X-GRPO objective:
\begin{equation}
\begin{aligned}
\mathcal{J}_{\mathrm{X\text{-}GRPO}}(\theta)
=\;&
\mathbb{E}_{(\mathbf{q},\mathbf{I})\sim\mathcal{D}}
\Bigg[
\frac{1}{G_TG_I}
\sum_{i=1}^{G_T}\sum_{j=1}^{G_I}
\Big(
\ell\big(\rho_T^{(i)},\widehat A_{\mathrm{net}}^{(i,j)}\big)
+\gamma\,
\ell\big(\rho_I^{(i,j)},\widehat A_{\mathrm{net}}^{(i,j)}\big)
\Big)
\Bigg]
\\[2pt]
&-\beta_T D_{\mathrm{KL}}
\!\big(\pi_{\theta,\mathrm{i2t}}\,\Vert\,\pi_{\mathrm{ref},\mathrm{i2t}}\big)
-\beta_I D_{\mathrm{KL}}
\!\big(\pi_{\theta,\mathrm{t2i}}\,\Vert\,\pi_{\mathrm{ref},\mathrm{t2i}}\big).
\end{aligned}
\end{equation}
The Stage-II training loss is
$\mathcal{L}_{\mathrm{Stage\text{-}II}}
=-\mathcal{J}_{\mathrm{X\text{-}GRPO}}(\theta)$. Here, $\gamma$ controls the relative contribution of the image-generation objective to the text-understanding objective, while $\beta_T$ and $\beta_I$ weight the KL regularization that constrains the text and image policies, respectively, toward their frozen reference policies. X-GRPO training details and the sign-consistency analysis of the shared cross-modal advantage are provided in Appendix~\ref{app:dual_grpo_algorithm_prop}. We further analyze representation evolution through layer-wise semantic probing in Appendix~\ref{sec:probing}, showing increased semantic separability after both training stages.\looseness-1

\section{Main Results}

\FigUnderstand
We train \modelnamenc{} using public multimodal datasets
and synthetic reasoning annotations, organized into three
primary collections: $\sim$50M generation--understanding
alignment examples, 15M visual instruction examples, and
20M visual reasoning examples.
The alignment collection comprises 10M description,
15M instruction-response, 20M reasoning-trace, and
5M text-to-image generation examples derived from shared
visual sources.
The instruction and reasoning collections cover captioning,
VQA, OCR, document understanding, and visual reasoning. Implementation and dataset details in Appendices~\ref{sec:implementation} and~\ref{sec:data}, respectively.

\textbf{Image Understanding and Reasoning.}
Table~\ref{tab:main_results} evaluates \modelnamenc{} across six
benchmarks spanning captioning, visual understanding, and multimodal
reasoning. We instantiate \modelnamenc{} on FLUX.2-Klein
(9B)~\citep{flux2klein} and FLUX.2-dev (32B)~\citep{flux2dev}.
FLUX.2-dev has twice as many single-stream Transformer blocks and a
larger hidden dimension. The 9B variant is comparable in scale to
several unified baselines and outperforms all on five of the
six benchmarks. Across VQAv2, MME-P, and GQA, it achieves mean relative
gains of 11.34\% over BAGEL and 6.02\% over MammothModa2, with a
13.92\% gain over MammothModa2 on GQA.
On multimodal reasoning, the 9B model achieves 68.82 on
MMMU~\citep{yue2024mmmu}, a 16.47\% relative improvement over
MammothModa2, and 80.43 on MathVista~\citep{lu2024mathvista}, within
0.75 points of MammothModa2. It also exceeds MiniCPM-o-4.5 (Instruct),
the strongest understanding-only baseline on both reasoning benchmarks,
by 1.22 points on MMMU and 0.33 points on MathVista. Scaling to
FLUX.2-dev improves all six scores and yields the highest results in
the table on COCO CIDEr, VQAv2, GQA, MMMU (74.05), and MathVista
(84.56). On MME-P, the 32B variant leads the unified models with
1544.0, while InternVL-3.0 achieves the highest overall score of
1748.10.
Additional OCRBenchV2 results and qualitative analyses of OCR and
complex visual reasoning are provided in Appendix~\ref{sec:ocr_complex}.

\TabMainUnd

\FigAttenUnd
Figure~\ref{fig:qual_understanding} compares \modelnamenc{} with BAGEL and MammothModa2 on fine-grained visual understanding. Beyond recognizing the overall scene, \modelnamenc{} consistently captures small, localized visual cues and task-relevant details that other unified models overlook. 
In the dashboard example, it correctly identifies the Dokan interface together with the sidebar menu, order-status pie chart, and sales graph, whereas BAGEL provides only a generic dashboard description, and MammothModa2 misinterprets it as a finance interface. Similarly,  \modelnamenc{} captures localized attributes of the hotel room, such as the colorful quilt and wall lamp, whereas the baselines omit these details or misclassify the scene. It reads the ``TRANS AM'' text on the car and uses it to identify the vehicle, demonstrating stronger grounding of fine-grained visual evidence in the generated response. Further qualitative analyses of evidence extraction, answerability, and complex and long mathematical reasoning are provided in Appendix~\ref{app:para_cot}.

To further support the analysis, Figure~\ref{fig:attn_understand} visualizes query-conditioned attention for the examples in Figure~\ref{fig:qual_understanding}, highlighting the visual evidence used by the model. \modelnamenc{} exhibits more concentrated query-conditioned activation on the relevant visual evidence, such as the dashboard statistics and pie chart in the first example and the vehicle body and identifying rear text in the second. In contrast, BAGEL and MammothModa2 show more diffuse or partially misaligned responses, suggesting weaker localization of the evidence required to answer the query. We further evaluate the transferability of X-GRPO across four additional unified multimodal architectures in Appendix~\ref{app:xgrpo_transfer}.

\FigCrossImage
\TabMultiImage
\textbf{Cross Image Understanding.} 
We evaluate \modelnamenc{} on MUIRBench and MMIU for multi-image reasoning, using Mantis-Instruct~\citep{jiang2024mantis} for training (Table~\ref{tab:multiimage}). \modelnamenc{} significantly outperforms SOTA unified models, improving over MammothModa2 by 26.04\% and 30.08\%, and over Muddit by 71.47\% and 81.37\% on MUIRBench and MMIU, respectively. This improvement is driven by block-wise diffusion, which supports the coherent long-form reasoning needed to integrate evidence across multiple images.

Figure~\ref{fig:cross_image_understanding} shows that \modelnamenc{} can aggregate evidence distributed across multiple images. It jointly identifies objects, retrieves their corresponding chart values, combines quantities across images to support numerical reasoning, localizes fine spatial cues such as the fire hydrant next to the target person, and compares object counts across image pairs.
Thus, \modelnamenc{} can preserve and integrate fine-grained visual evidence across views rather than reasoning from each image independently. 

\TabGeneration
\textbf{Generation.} Table~\ref{tab:generation_results} evaluates text-to-image generation on GenEval~\citep{ghosh2023geneval} and DPGBench~\citep{hu2024ella}. GenEval measures compositional prompt following across object presence, counting, color, spatial relations, and attribute binding. DPGBench evaluates semantic fidelity under dense and complex textual descriptions. \modelnamenc{} achieves the best performance on both benchmarks, improving the pretrained Flux~2-Klein backbone by 12.35\% on GenEval and 8.13\% on DPGBench. It surpasses Flow-GRPO by 2.25\% and 5.28\%, respectively, showing that X-GRPO improves visual alignment beyond image-side reward optimization alone.   We train and evaluate FlowGRPO and DanceGRPO on the Flux2-9B Klien Version to enable a direct comparison under our dataset configuration.
\modelnamenc{} yields average gains of 2.46\% over BAGEL and 3.16\% over MammothModa2 across both benchmarks. Clearly,  jointly aligning the language and visual pathways strengthens generation without sacrificing multimodal understanding. The full table for GenEval and DPGBench is in Appendix~\ref{app:detailed_generation}. Additional qualitative comparisons of T2I with alignment baselines are provided in Appendix~\ref{app:para_align}.

\FigGeneration

Figure~\ref{fig:qual_generation} shows that \modelnamenc{} more faithfully preserves fine-grained prompt constraints, including subject-specific color bindings in the first example and the exact ``ICLR'' text in the second. In contrast, SOTA models exhibit attribute inconsistencies, incomplete compositions, or text-rendering errors such as ``ICCLR'' and ``ICL''. Additional generation results across diverse visual domains and aspect ratios are shown in Figure~\ref{fig:ratios}.

\section{Ablation Results}

Table~\ref{tab:ablation} presents a detailed ablation of \modelnamenc{}. Here, $\mathcal{N}$ denotes group normalization, $\mathcal{J}_T$ and $\mathcal{J}_I$ denote the text-only and image-only GRPO objectives, and $\mathcal{R}_{\mathrm{pres}}$ denotes the image-preservation penalty. Additional ablations on reasoning length, VLM judge choice, text-representation depth, and LoRA rank are provided in Appendix~\ref{sec:lora}.

\TabAblation

\textbf{Reward formulation, optimization pathways, and reasoning design.}
Removing Stage-II X-GRPO leaves the Stage-I model and reduces performance from 68.82/0.91 to 62.03/0.79. Understanding-only GRPO retains only the text-side objective $\mathcal{J}_T$ and achieves 66.54/0.85, while image-only GRPO uses only $\mathcal{J}_I$ and reaches 63.22/0.85. Both improve over the Stage-I model but remain below the full joint configuration. Positive gating improves the text-only baseline with signed advantage term.
We next compare three alternatives to the positive-gated coupling $[\widehat{A}T]+[\widehat{A}I]+$. Additive coupling sums the separately normalized advantages, $\widehat{A}_T+\lambda\widehat{A}_I$, and achieves 64.03/0.86. The normalized reward-sum variant combines the raw rewards before group normalization, $\mathcal{N}(R_T+\lambda R_I)$, and obtains 64.01/0.83; both variants use $\lambda=0.88$. The signed product $\widehat{A}_T\widehat{A}_I$ reaches 63.12/0.82. This formulation assigns positive credit when both advantages are negative, reinforcing pairs whose rewards fall below their respective group means. The positive gate excludes these pairs and assigns positive credit only when both advantages are positive.
For reasoning design, removing explicit intermediate reasoning reduces performance to 64.12/0.84. Replacing block-wise generation with full-sequence denoising, which jointly denoises the response without sequential conditioning on completed blocks, yields 65.37/0.84. These results support retaining both intermediate reasoning and causal context across response blocks.
\looseness=-1

\textbf{Source image access.}
We assess the contribution of direct image conditioning to instruction generation by replacing $\mathcal{G}{\psi}(q,I,A^{(i)})$ with $\mathcal{G}{\psi}(q,A^{(i)})$. The instruction generator receives only the query and sampled response; the understanding pathway and image-reward evaluation retain access to the source image. This variant achieves 66.88 on MMMU and 0.88 on GenEval, compared with 68.82 and 0.91 for the full configuration. Instructions derived from the query and response retain much of the performance, while supplying the source image as additional context improves MMMU by 1.94 percentage points and GenEval by 0.03.

\textbf{Generation Rewards.}
HPSv3 alone achieves 66.88 on MMMU and 0.86 GenEval, while adding SigLIP improves performance to 67.59/0.88 by strengthening image--text semantic alignment. Including the VLM reward increases performance to 68.82/0.91. Thus, semantic feedback complements perceptual quality and embedding similarity to achieve more faithful cross-modal optimization. 

\FigAbl

\textbf{X-GRPO Group Size.}
Figure~\ref{fig:albation}(a) shows the effect of the number of groups (G) used for group-relative optimization. Increasing G consistently improves  performance on both MMMU and GenEval, 
as larger groups provide more diverse samples and more reliable relative advantages. \modelnamenc{} use G=8 by default as a practical trade-off between performance and rollout cost.

\textbf{Reasoning Block Size.}
Figure~\ref{fig:albation}(b) evaluates block sizes from 8 to 512 tokens.
A block size of 32 achieves the highest accuracy, reaching 68.82 on MMMU and 80.43
on MathVista,hence used as the default in our experiments. 
Larger blocks reduce performance.
Together with the full-sequence denoising comparison
in Table~\ref{tab:ablation}, these results support
block-wise generation.

\begin{table}[t]
\centering
\caption{Initialization and adaptation
controls for UniFlux-9B. Stage-I controls use matched data
and compute; Stage I+II includes additional X-GRPO training.
All configurations train the answer-token embeddings and
vocabulary head. COCO reports CIDEr. Higher is better for
all metrics.}
\label{tab:pretraining_controls}
\small
\setlength{\tabcolsep}{3pt}
\renewcommand{\arraystretch}{1.10}
\resizebox{\linewidth}{!}{%
\begin{tabular}{lcccccccc}
\toprule
Initialization / Adaptation &
COCO $\uparrow$ & VQAv2 $\uparrow$ & MME $\uparrow$ &
GQA $\uparrow$ & MMMU $\uparrow$ & MathVista $\uparrow$ &
GenEval $\uparrow$ & DPG-Bench $\uparrow$ \\
\midrule
\textbf{Pretrained, Stage I+II}
& \textbf{73.33} & \textbf{76.78} & \textbf{1472} &
\textbf{73.17} & \textbf{68.82} & \textbf{80.43} &
\textbf{0.91} & \textbf{90.08} \\
\midrule
Pretrained, Stage I (LoRA)
& 66.21 & 71.29 & 1362 & 65.11 & 62.03 & 66.29 & 0.79 & 82.29 \\
Pretrained, frozen
& 54.12 & 55.54 & 1211 & 42.24 & 31.04 & 35.02 & 0.77 & 78.77 \\
Random, frozen
& 14.44 & 9.89 & 178 & 10.11 & 9.44 & 6.67 & 0.15 & 12.39 \\
Random, Stage I (LoRA)
& 16.38 & 12.17 & 235 & 13.43 & 12.15 & 8.29 & 0.21 & 17.72 \\
Random, Stage I (full)
& 58.39 & 59.42 & 1270 & 49.72 & 37.49 & 40.15 & 0.68 & 70.14 \\
\bottomrule
\end{tabular}%
}
\end{table}

\textbf{Contribution of Pretrained Representations.} To measure what FLUX pretraining contributes to reasoning
and image generation, we vary backbone initialization and
trainable weights under matched Stage-I data and compute budgets
(Table~\ref{tab:pretraining_controls}). We keep the external text
encoder, VAE, and evaluation settings fixed. The frozen controls
train only the answer-token embeddings and vocabulary head. The
adaptation controls add LoRA or, for the random backbone,
update all MM-DiT weights. With both backbones frozen, pretrained initialization raises
MMMU from 9.44 to 31.04 and MathVista from 6.67 to 35.02, showing
that the trained language interface can access task-relevant
information in the pretrained text stream. The same comparison
also favors pretraining on image generation, with GenEval rising
from 0.15 to 0.77 and DPG-Bench from 12.39 to 78.77.~\looseness-1

Under the same Stage-I LoRA recipe, pretrained initialization
improves all eight metrics over random initialization. Compared
with the strongest random control, which trains the full MM-DiT
backbone, pretrained LoRA yields relative gains of 65.46\% on
MMMU, 65.11\% on MathVista, 16.18\% on GenEval, and 17.32\% on
DPG-Bench. Relative to the frozen pretrained control, Stage-I LoRA
further improves GenEval by 2.60\% and DPG-Bench by 4.47\%.\looseness-1

\begin{wrapfigure}{r}{0.6\textwidth}
    \centering
    \includegraphics[width=\linewidth]{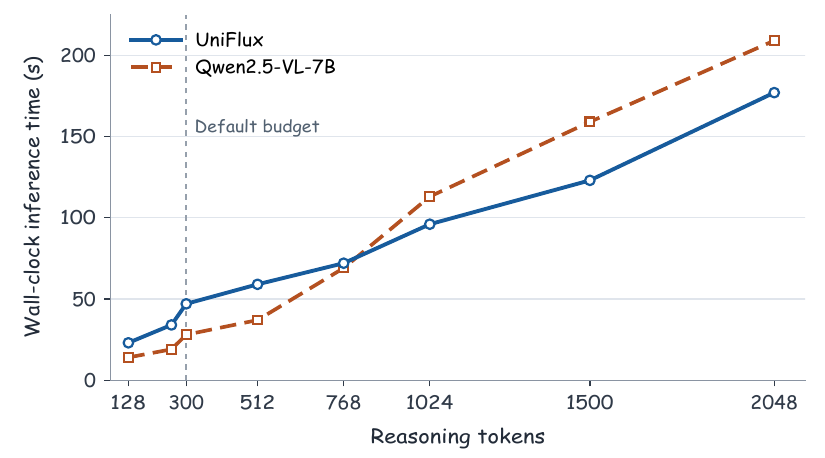}
    \vspace{-0.4cm}
    \caption{\textbf{Wall-clock inference time by reasoning
    length.}}
    \label{fig:reasoning_inference_time}
\end{wrapfigure}
\noindent \textbf{Inference time.}
Figure~\ref{fig:reasoning_inference_time} compares UniFlux
with Qwen2.5-VL-7B across reasoning-token budgets. We use a batch
size of 4 for both models. UniFlux timings include all three guidance
forward passes at each denoising step. At the default
budget of 300 tokens, UniFlux takes 47~s versus 28~s for Qwen.
The gap narrows to 3~s at 768 tokens (72~s versus 69~s).
UniFlux is faster at all three tested budgets from 1{,}024 to
2{,}048 tokens, with 15.0\% lower latency at 1{,}024 tokens
(96~s versus 113~s) and 15.3\% lower latency at 2{,}048 tokens
(177~s versus 209~s).

\section{Conclusion}
We introduced \textbf{\modelnamenc{}}, a unified multimodal framework that repurposes the text stream of a pretrained MM-DiT for visual understanding and reasoning while preserving its image-generation capability. Our framework combines block-wise discrete flow matching for coherent, variable-length reasoning with X-GRPO for joint alignment of understanding and generation through coupled language- and image-side rewards. Extensive experiments demonstrate strong performance across multimodal understanding, reasoning, OCR, and image generation, highlighting pretrained MM-DiTs as a promising foundation for unified multimodal models.\looseness-1

\bibliography{iclr2027_conference}
\bibliographystyle{plainnat}
\clearpage

\appendix

\startcontents[appendix]

\section*{Appendix}

\begingroup
    \small
    \printcontents[appendix]{}{1}{%
        \setcounter{tocdepth}{3}
    }
\endgroup

\clearpage

\section{Implementation Details}
\label{sec:implementation}

\begin{table*}[t]
\centering
\caption{\textbf{\modelnamenc{} training configuration.}
The effective global batch counts training examples in Stage I
and input prompts before rollout expansion in Stage II.}
\label{tab:implementation}

\small
\setlength{\tabcolsep}{6pt}
\renewcommand{\arraystretch}{1.08}

\begin{tabularx}{\textwidth}{
  @{}
  >{\raggedright\arraybackslash}p{0.23\textwidth}
  >{\raggedright\arraybackslash}X
  >{\raggedright\arraybackslash}X
  @{}
}
\toprule
\rowcolor{black!6}
\textbf{Configuration}
& \textbf{Stage I:}\newline Understanding Alignment
& \textbf{Stage II:}\newline X-GRPO Alignment \\
\midrule

Objective
& Block-wise discrete flow matching
& Cross-modal X-GRPO \\

Initialization
& Pretrained MM-DiT
& Stage-I checkpoint with LoRA adapters merged \\

Trainable parameters
& Text-stream LoRA, token embedding, and vocabulary head
& Full multimodal model \\

\addlinespace[4pt]

Optimizer steps
& $15{,}000$
& $3{,}000$ \\

Gradient accumulation
& 4
& 4 \\

Effective global batch
& $2{,}560$ examples
& $1{,}536$ prompts \\

\addlinespace[4pt]

Optimizer
& AdamW, $(\beta_1,\beta_2)=(0.95,0.99)$
& Muon \\

Learning rate
& $10^{-7}\rightarrow2\times10^{-5}$
& $10^{-9}\rightarrow5\times10^{-6}$ \\

LR schedule
& 2,000-step warmup, then cosine annealing
& Linear \\

Weight decay
& $10^{-2}$
& $10^{-1}$ \\

\addlinespace[4pt]

LoRA configuration
& Rank $r=64$, scaling $\alpha=16$
& Merged before full-model fine-tuning \\

LoRA target modules
& Q-proj, K-proj, V-proj, Out-proj, and In-proj
& No separate LoRA adapters after merging \\

\addlinespace[4pt]

Text length setting
& 1,024 tokens for training
& 768 tokens for rollouts \\

Response block size
& $L_{\mathrm{blk}}=32$
& $L_{\mathrm{blk}}=32$ \\

Image resolutions
& $512\times512$, $512\times1024$, $1024\times512$,
  $256\times512$, and $512\times256$
& Variable-resolution batches up to $1024\times1024$ \\

Precision
& BF16 training
& FP32 rollouts; BF16 policy updates \\

\bottomrule
\end{tabularx}
\vspace{0.1cm}
\end{table*}

\begin{table*}[t]
\centering
\caption{\textbf{Sampling configuration.}
The training-time step-size setting
$\Delta t_{\mathrm{train}}=1/1000$ is distinct from the 5-step
text sampler used for both RL rollouts and inference. Each input
produces eight text responses and 64 generated images.}
\label{tab:rollout_configuration}

\small
\setlength{\tabcolsep}{6pt}
\renewcommand{\arraystretch}{1.08}

\begin{tabularx}{\textwidth}{
  @{}
  >{\raggedright\arraybackslash}p{0.23\textwidth}
  >{\raggedright\arraybackslash}X
  >{\raggedright\arraybackslash}X
  @{}
}
\toprule
\rowcolor{black!6}
\textbf{Configuration}
& \textbf{Image-to-Text}
& \textbf{Text-to-Image} \\
\midrule

Sampler
& $\tau$-leaping
& Euler--Ancestral \\

RL rollout iterations
& 5 per response block
& 40 per image \\

Inference iterations
& 5 per response block
& 40 per image \\

\addlinespace[4pt]

Guidance references
& Separate null-image and no-history predictions
& Null-text prediction \\

Reported CFG scale
& $6.0$
& $8.0$ \\

Categorical temperature
& $0.95$
& -- \\

Vocabulary truncation
& None; full-vocabulary sampling
& -- \\

\addlinespace[4pt]

RL rollout length
& Maximum sequence length 768 tokens
& -- \\

Default evaluation setting
& 300 reasoning tokens
& Up to $1024\times1024$ pixels \\

\addlinespace[4pt]

Text responses per input
& $G_T=8$
& -- \\

Instructions per response
& One
& -- \\

Images per instruction
& --
& $G_I=8$ \\

\midrule
\rowcolor{black!4}
Response--image pairs
& \multicolumn{2}{l@{}}{$G_TG_I=64$ per input} \\

\bottomrule
\end{tabularx}
\end{table*}

\textbf{Stage I: Multimodal understanding alignment.}
We optimize the block-wise discrete flow-matching objective for
$15{,}000$ optimizer steps.
Following Sec.~\ref{sec:method}, the pretrained MM-DiT weights remain
frozen, while the text-stream LoRA modules, token embedding, and
vocabulary prediction head are trained. LoRA uses rank $r=64$ and
scaling factor $\alpha=16$. The token embedding and prediction head
use the vocabulary of the original MM-DiT text encoder.

We accumulate gradients over four steps for an effective global
batch of 2,560 examples per optimizer update.
Optimization uses AdamW with $(\beta_1,\beta_2)=(0.95, 0.99)$ and
weight decay $10^{-2}$. The learning rate increases linearly from
$10^{-7}$ to $2\times10^{-5}$ over the first 2,000 optimizer steps
and subsequently follows cosine annealing. Training uses BF16 precision.

The maximum training reasoning-sequence length is 1,024 tokens, with
32 tokens per response block. We denote the block length by
$L_{\mathrm{blk}}=32$ and the number of blocks in a response by $B$.
The training-time step-size setting is
$\Delta t_{\mathrm{train}}=1/1000$; this setting is separate from
both the optimizer-step count and the rollout/inference sampling budget.
Images are assigned to aspect-ratio-preserving padded resolution
buckets: $512\times512$, $512\times1024$, $1024\times512$,
$256\times512$, and $512\times256$.

\textbf{Stage II: Cross-modal X-GRPO alignment.}
We initialize Stage II from the Stage-I checkpoint by merging
the learned LoRA updates into their corresponding backbone
projection weights. We then fine-tune the full multimodal model
using X-GRPO, allowing the understanding and generation
objectives to jointly update the shared backbone and output
interfaces. Training runs for 3,000 optimizer steps. We accumulate
gradients over four steps for an effective global batch of 1,536
input prompts per update, before response and image sampling.

Optimization uses Muon with weight decay $10^{-1}$ and a linear
learning-rate schedule, with an initial rate of $10^{-9}$ and
a maximum rate of $5\times10^{-6}$. Text rollouts use a maximum
sequence length of 768 tokens and 32-token response blocks.
Image rollouts use variable resolutions up to $1024\times1024$.
Rollouts are sampled in FP32, and policy updates use BF16.

\textbf{Parameter accounting.} The reported 9B and 32B values denote the MM-DiT backbone sizes. UniFlux-9B uses Qwen3-8B (approximately 8.2B parameters) as its text encoder, while UniFlux-32B uses Mistral-Small-3.2-24B-Instruct-2506 (approximately 24B parameters). These encoders are frozen, and their query-conditioning representations are precomputed and cached during Stage I. With cached query features available at inference, the encoders are not executed during decoding. Language responses are generated by the adapted MM-DiT text stream and vocabulary head. The parameter counts in Table 1 therefore refer to the MM-DiT backbones, with the auxiliary frozen encoder sizes specified here separately.

\textbf{Hierarchical rollout construction.}
For an input image--query pair $(I,q)$, the understanding pathway
samples $G_T=8$ responses $\{A^{(r)}\}_{r=1}^{G_T}$.
Each response is converted into one image-generation instruction,
$X^{(r)}=G_\psi(q,I,A^{(r)})$.
For each instruction, the generation pathway samples
$G_I=8$ images $\{\widehat I^{(r,j)}\}_{j=1}^{G_I}$.
Thus, each input yields eight distinct response trajectories,
eight instructions, and 64 image trajectories, forming
$G_TG_I=64$ response--instruction--image triples.
The images associated with a response share its text trajectory
and derived instruction.

Following the main method, text rewards are normalized across the
eight responses for an input, while image rewards are normalized
across all 64 generated images for that input. We subtract the group
mean and divide by the population standard deviation plus $10^{-8}$;
zero-variance groups receive zero advantages.

\textbf{Rollout and inference budgets.}
Both text inference and RL text rollouts use $N_T=5$ sampling
iterations per response block. The training-time setting
$\Delta t_{\mathrm{train}}=1/1000$ does not specify the number of
sampling iterations used for either procedure.
The default evaluation reasoning-token setting is 300, whereas
the maximum rollout sequence length is 768.
Text-to-image rollouts and inference use 40 Euler--Ancestral steps.

\textbf{Classifier-free guidance at inference.}
Let $H=\widehat{\mathbf y}_{<b}$ denote the completed
response prefix. For text generation, we evaluate the
conditional prediction together with separate null-image
and no-history reference predictions:
\begin{equation}
\begin{aligned}
\log \widehat{\pi}_{\theta \mathrm{i2t}}
&=
\log \pi_{\theta \mathrm{i2t}}(\cdot\mid I,q,H)\\
&\quad+
6.0\left[
\log \pi_{\theta \mathrm{i2t}}(\cdot\mid I,q,H)
-
\log \pi_{\theta \mathrm{i2t}}(\cdot\mid\varnothing,q,H)
\right]\\
&\quad+
6.0\left[
\log \pi_{\theta \mathrm{i2t}}(\cdot\mid I,q,H)
-
\log \pi_{\theta \mathrm{i2t}}(\cdot\mid I,q,\varnothing)
\right]
-\log Z_T.
\end{aligned}
\end{equation}
The first guidance term amplifies the prediction difference
induced by visual conditioning, while the second amplifies
the difference induced by the completed response prefix.
These two terms strengthen the influence of the input image
and preceding reasoning context, respectively.
All three branches retain the query and current noisy block.

For image generation, the corresponding log-space
guidance expression is
\begin{equation}
\begin{aligned}
\log \widehat{\pi}_{\theta \mathrm{t2i}}
&=
\log \pi_{\theta \mathrm{t2i}}(\cdot\mid\varnothing)\\
&\quad+
8.0\left[
\log \pi_{\theta \mathrm{t2i}}(\cdot\mid X)
-
\log \pi_{\theta \mathrm{t2i}}(\cdot\mid\varnothing)
\right]
-\log Z_I.
\end{aligned}
\end{equation}
Here, $H$ denotes the completed response prefix,
$X$ is the image-generation instruction, and
$Z_T,Z_I$ normalize the guided policies.
The current noisy state and timestep are implicit.

\begin{figure*}[t]
\centering
\includegraphics[width=\textwidth]{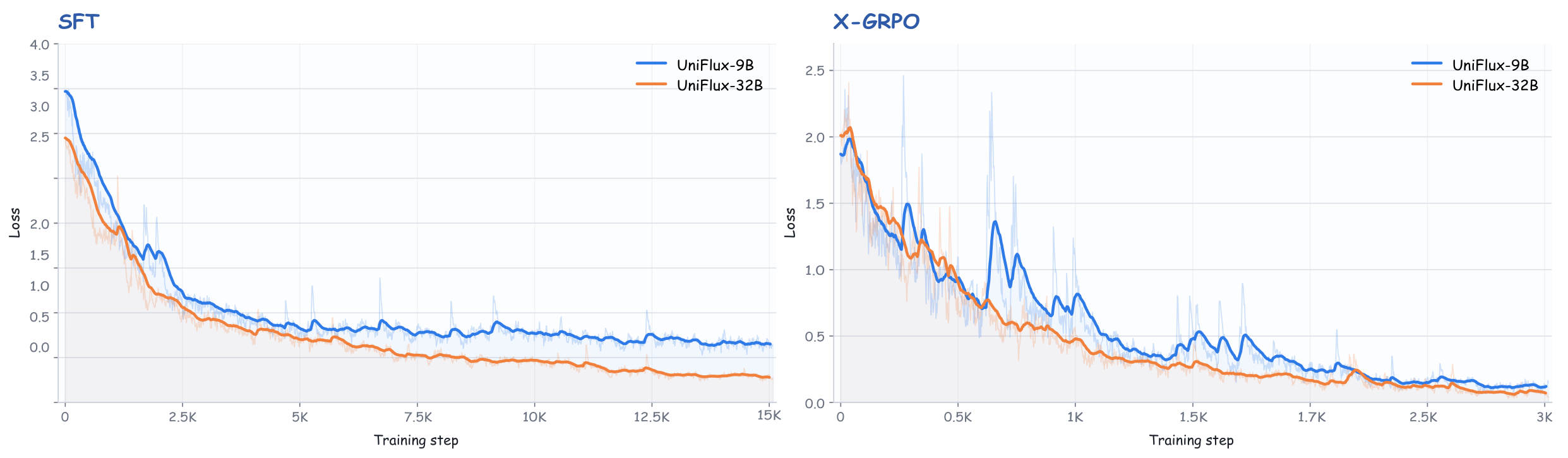}
\caption{\textbf{Training dynamics of \modelnamenc{}.}
Optimization trajectories of the 9B and 32B variants during
Stage-I supervised fine-tuning (left) and Stage-II X-GRPO alignment
(right). Both stages show an initial decrease in their respective
objectives followed by more stable optimization. The displayed
Stage-II trajectory exhibits greater early variation for the 9B model.}
\label{fig:training_dynamics}
\vspace{-0.3cm}
\end{figure*}

\textbf{Text policy and rollout computation.}
To reduce repeated policy-evaluation cost, we cache the
old-policy categorical log-probabilities, indexed by response,
block, denoising timestep, and scored token position.
During optimization, we recompute current-policy predictions
on the corresponding noisy block states and token targets,
using the same conditioning and scoring configuration.

Let $\mathcal E_i$ denote the set of scored
block--timestep--position indices for response $i$.
For each $(b,n,k)\in\mathcal E_i$, define
\begin{equation}
\ell_{\theta,b,n,k}^{(i)}
=
\log p_\theta^T
\left(
y_{b,n,k}^{\star(i)}
\mid
\widetilde{\mathbf y}_{b,n}^{(i)},t_n,c_b^{(i)}
\right),
\end{equation}
where $y_{b,n,k}^{\star(i)}$ is the recorded scoring target,
$\widetilde{\mathbf y}_{b,n}^{(i)}$ is the noisy block state,
and $c_b^{(i)}=(I,Q,\widehat{\mathbf y}_{<b}^{(i)})$.
The distribution $p_\theta^T$ is the untruncated categorical
distribution used for policy scoring.

\textbf{Training dynamics.}
Figure~\ref{fig:training_dynamics} reports the optimization trajectories
of the \modelnamenc{}-9B and \modelnamenc{}-32B variants.
Stage-I losses decrease rapidly at the beginning and more gradually
later in training. Stage II exhibits greater early fluctuations,
particularly for the 9B variant, before becoming more stable over
the displayed interval. These curves characterize the reported
optimization objectives; downstream performance is evaluated separately.

\section{Dataset}
\label{sec:data}

We construct the training data from public multimodal datasets and synthetic
reasoning annotations. The data comprise three collections:
generation--understanding alignment ($50.0$M), visual instruction tuning
($15.0$M), and visual reasoning ($20.0$M), detailed in
Sections~\ref{sec:data_align}--\ref{sec:data_reason}.
Counts are approximate and refer to task examples; an image may be paired
with multiple supervision targets across tasks and collections.
Multi-reference image data are described in Section~\ref{sec:data_multiref}.

\begin{table}[t]
\centering
\caption{Composition of the three training collections. Counts denote task examples. Source contributions total $14.998$M for instruction tuning and $20.018$M for reasoning; collection totals are rounded.}
\label{tab:data_composition}
\label{tab:alignment_tasks}
\label{tab:vit_data}
\label{tab:reasoning_data}
\footnotesize
\setlength{\tabcolsep}{4pt}
\renewcommand{\arraystretch}{1.12}
\textbf{(a) Generation--understanding alignment}\par\vspace{3pt}
\begin{tabularx}{\linewidth}{@{}*{4}{>{\centering\arraybackslash}X}r@{}}
\toprule
\shortstack{Image $\to$\\detailed description} &
\shortstack{Image $\to$\\instruction response} &
\shortstack{Image $\to$\\reasoning trace} &
\shortstack{Text $\to$\\image generation} & \textbf{Total} \\
\midrule
10.0M & 15.0M & 20.0M & 5.0M & \textbf{50.0M} \\
\bottomrule
\end{tabularx}
\par\vspace{8pt}
\begin{tabularx}{\linewidth}{@{}Lr@{\hspace{14pt}}Lr@{}}
\multicolumn{2}{@{}l}{\textbf{(b) Visual instruction tuning}} &
\multicolumn{2}{l@{}}{\textbf{(c) Visual reasoning}} \\
\cmidrule(r){1-2}\cmidrule(l){3-4}
\textbf{Source} & \textbf{Examples} & \textbf{Source} & \textbf{Examples} \\
\cmidrule(r){1-2}\cmidrule(l){3-4}
ShareGPT4V~\citep{chen2024sharegpt4v} & 1.2M & ShareGPT4V Reasoning~\citep{chen2024sharegpt4v} & 1.2M \\
M$^3$IT~\citep{li2023m3it} & 2.4M & Visual Genome QA~\citep{krishna2017visualgenome} & 1.7M \\
LLaVA-Instruct-150K~\citep{liu2023llava} & 158K & LLaVA-OneVision-1.5 (Stage 2)~\citep{an2025llava} & 15.0M \\
Mammoth-VL~\citep{guo2025mammoth} & 10.0M & ScienceQA~\citep{lu2022scienceqa} & 21K \\
OCR-VQA~\citep{mishra2019ocrvqa} & 1.0M & ChartQA~\citep{masry2022chartqa} & 32K \\
TextCaps~\citep{sidorov2020textcaps} & 143K & DocVQA~\citep{mathew2021docvqa} & 50K \\
DocVQA~\citep{mathew2021docvqa} & 50K & AI2D~\citep{kembhavi2016ai2d} & 15K \\
ChartQA~\citep{masry2022chartqa} & 32K & Synthetic GPT-4V CoT~\citep{openai2023gpt4} & 2.0M \\
AI2D~\citep{kembhavi2016ai2d} & 15K & & \\
\cmidrule(r){1-2}\cmidrule(l){3-4}
\textbf{Total (approximately)} & \textbf{15.0M} & \textbf{Total (approximately)} & \textbf{20.0M} \\
\cmidrule(r){1-2}\cmidrule(l){3-4}
\end{tabularx}
\end{table}

\subsection{Generation--Understanding Alignment Data}
\label{sec:data_align}

The alignment collection contains four tasks constructed from a shared
pool of images: detailed image description, instruction response,
reasoning trace prediction, and text-to-image generation.
Image sources include ShareGPT4V~\citep{chen2024sharegpt4v},
M$^3$IT~\citep{li2023m3it}, and
LLaVA-Instruct-150K~\citep{liu2023llava}.
For the first three tasks, the input is an image paired with a task
instruction, and the target is the corresponding description, response,
or reasoning trace. For text-to-image generation, the input is a textual
description and the target is its associated image.

Table~\ref{tab:data_composition}(a) lists $10.0$M description examples,
$15.0$M instruction-response examples, $20.0$M reasoning-trace examples,
and $5.0$M image-generation examples. The collection therefore contains
approximately $45.0$M text-target examples and $5.0$M image-target examples.

\subsection{Visual Instruction Tuning Data}
\label{sec:data_vit}

The visual instruction collection contains approximately $15.0$M examples
covering captioning, visual question answering, optical character
recognition (OCR), document understanding, chart interpretation, and
diagram reasoning. ShareGPT4V~\citep{chen2024sharegpt4v} and
TextCaps~\citep{sidorov2020textcaps} contain image descriptions and
text-aware captions. OCR-VQA~\citep{mishra2019ocrvqa},
DocVQA~\citep{mathew2021docvqa}, ChartQA~\citep{masry2022chartqa}, and
AI2D~\citep{kembhavi2016ai2d} contain reading and structured visual
understanding examples. The collection also includes multimodal
instructions from M$^3$IT and LLaVA-Instruct-150K~\citep{liu2023llava},
and open-ended, scientific, and mathematical question--answer examples
from Mammoth-VL~\citep{guo2025mammoth}.
Table~\ref{tab:data_composition}(b) reports the source contributions, which sum to
$14.998$M examples.

\subsection{Visual Reasoning Data}
\label{sec:data_reason}

The visual reasoning collection contains approximately $20.0$M examples
covering scientific question answering, diagram understanding, document
and chart reasoning, and visual commonsense reasoning. It combines
source question--answer annotations and generated reasoning traces.
As listed in Table~\ref{tab:data_composition}(c), the sources include
ShareGPT4V~\citep{chen2024sharegpt4v},
Visual Genome~\citep{krishna2017visualgenome},
ScienceQA~\citep{lu2022scienceqa}, ChartQA~\citep{masry2022chartqa},
DocVQA~\citep{mathew2021docvqa}, and AI2D~\citep{kembhavi2016ai2d}.
LLaVA-OneVision-1.5 Stage~2~\citep{an2025llava} contributes $15.0$M
examples.
The collection also contains $2.0$M synthetic chain-of-thought
examples generated with GPT-4V~\citep{openai2023gpt4}.
These examples include intermediate reasoning steps and are filtered
for answer correctness and formatting before inclusion.

\subsection{Multi-Reference Image Understanding Data}
\label{sec:data_multiref}

We use Mantis-Instruct~\citep{jiang2024mantis} for multi-image
understanding. It contains $721$K interleaved instruction examples from
$14$ subsets, covering co-reference, comparison, reasoning, and temporal
understanding. The examples combine multiple images and text within
multi-turn dialogues. Mantis-Instruct is reported separately from the
source contributions in Table~\ref{tab:data_composition}(b,c).

\subsection{Data Curation and Preprocessing}
\label{sec:data_curation}

We remove near-duplicate images and discard caption-bearing image--text
pairs with empty, excessively short, or predominantly boilerplate captions.
Examples are formatted by task: image descriptions and instruction
responses use textual targets; reasoning examples retain their associated
reasoning annotations; and image-generation examples pair textual
descriptions with target images. Multi-reference examples preserve the
interleaved image--text dialogue structure.

\section{Extended Related Work}
\label{sec:ex_related_work}

\subsection{Multimodal Diffusion Transformers}

Recent text-to-image models have increasingly adopted Multimodal Diffusion Transformer (MM-DiT) architectures, including Stable Diffusion 3~\citep{esser2024scaling} and FLUX.1~\citep{flux2024}. Earlier U-Net-based latent diffusion models~\citep{rombach2022high, podell2024sdxl} typically combine image self-attention with cross-attention to text embeddings. MM-DiTs apply joint attention over image and text tokens, allowing both representations to exchange information and update throughout the network. This changes how textual conditions interact with visual features during denoising and has motivated adaptations of editing, control, and interpretability methods originally developed for U-Net architectures.

\citep{shin2025exploring} provide a structural analysis of MM-DiT attention, showing that the joint attention matrix admits a 2×2 block decomposition into image-to-image (I2I), text-to-image (T2I), image-to-text (I2T), and text-to-text (T2T) sub-blocks, of which I2I behaves analogously to U-Net self-attention and T2I to its cross-attention. They exploit this structure for training-free prompt-based editing by replacing the target branch's image-side query and key projections with those of a source branch during early denoising steps. A key observation is that intervening at the projection level rather than at the post-softmax attention map preserves fused scaled dot-product attention kernels, avoiding a roughly 3× inference slowdown. Their method generalizes across SD3, SD3.5, and Flux.1 variants composes with rectified-flow inversion~\citep{liu2022flow} for real-image editing.\looseness-1

\subsection{Unified Models for Generation and Understanding}

Large language models have become the dominant paradigm for multimodal
understanding and reasoning, while diffusion and flow-based models remain
the prevailing choice for high-fidelity visual generation\citep{shi2025muddit, yang2026mmada, Susladkar_2026_CVPR, swerdlow2025unidisc, susladkar2025motionaura}. Recent work has
therefore explored how these capabilities can be combined within a unified
model\citep{deng2025bagel, xie2024showo, xie2025showo2, pmlr-v306-susladkar26a}. Existing approaches can be broadly organized into three categories
according to the objectives used for textual and visual generation.

The first category adopts \textit{autoregressive modeling for both
understanding and generation}. Models such as Chameleon, LWM, Emu3, and
Janus-Pro quantize visual content into discrete tokens and apply causal
next-token prediction to interleaved text--vision sequences
\citep{chameleonteam2024chameleon,liu2024lwm,wang2024emu3,chen2025januspro}.
Although this provides a homogeneous training objective, visual generation
requires sequentially decoding long image or video token sequences, creating
a substantial inference bottleneck at high spatial and temporal resolutions.

The second category combines \textit{autoregressive language modeling with
diffusion or flow-based visual generation}. Show-o uses autoregressive
decoding for text and masked discrete diffusion for image tokens
\citep{xie2024showo}, while Show-o2, Transfusion, BAGEL, MammothModa2,
JanusFlow, and MonoFormer combine next-token prediction with continuous
diffusion or flow matching for visual synthesis
\citep{xie2025showo2,zhou2024transfusion,deng2025bagel,
shen2025mammothmoda2,ma2024janusflow,zhao2024monoformer}.
Although these methods differ in how extensively parameters are shared,
they optimize distinct language and visual objectives, making unified
training a multi-objective optimization and cross-modal alignment problem.

The third category eliminates autoregressive decoding and employs
\textit{diffusion or flow modeling for both understanding and generation}.
D-DiT combines continuous flow matching for image latents with discrete
masked diffusion for text \citep{li2025dualdiffusion}. UniDisc and Muddit
instead represent both modalities as discrete tokens and apply masked
discrete diffusion to image and text prediction
\citep{swerdlow2025unidisc,shi2025muddit}. Related approaches further explore
large-scale multimodal masked diffusion, as in MMaDA~\citep{yang2026mmada}, or discrete flow
matching across both modalities, as in FUDOKI~\citep{wang2026fudoki}.\looseness-1

\subsection{Preference and Reward Optimization for Generative Models}

\textbf{Reinforcement learning from human feedback in language models.}
Aligning generative models with human preferences was first established at
scale for large language models. The canonical recipe trains a reward model
on human comparison data and optimizes the policy against it with Proximal
Policy Optimization (PPO)~\citep{ouyang2022instructgpt, schulman2017ppo}.
Direct Preference Optimization
(DPO)~\citep{rafailov2023dpo} subsequently showed that the reward-modeling
and RL stages could be collapsed into a single supervised objective over
preference pairs, trading some performance for substantially lower cost and
complexity. More recently, Group Relative Policy Optimization (GRPO),
introduced in DeepSeekMath~\citep{shao2024grpo} and scaled in
DeepSeek-R1~\citep{guo2025deepseekr1}, removed the value network entirely: it
samples a group of completions per prompt and computes each completion's
advantage by standardizing its reward against the group. This
group-relative formulation underpins much of the recent progress in LLM
reasoning and has become the dominant on-policy alternative to PPO and DPO.

\textbf{Reward optimization for diffusion and flow-matching generation.}
A parallel line of work transfers these ideas to visual generation. Early
policy-gradient methods such as DDPO~\citep{black2023ddpo} and
DPOK~\citep{fan2023dpok} cast the denoising process as a Markov decision
process and optimize a black-box reward, but proved unstable beyond small
prompt sets. Differentiable-reward methods like ReFL~\citep{xu2023imagereward}
backpropagate reward gradients directly, at the cost of requiring a
differentiable reward and incurring heavy memory overhead, while
Diffusion-DPO~\citep{wallace2024diffusiondpo} adapts the DPO objective to
preference pairs of images. The arrival of GRPO has prompted a wave of
online RL methods for flow-matching models. DanceGRPO~\citep{xue2025dancegrpo}
and Flow-GRPO~\citep{liu2025flowgrpo} concurrently adapt GRPO to rectified
flows, both converting the deterministic sampling ODE into an equivalent
SDE that preserves the model's marginal distributions while enabling the
stochastic rollouts that policy-gradient estimation requires; Flow-GRPO
additionally introduces a denoising-reduction strategy and reports large
gains on compositional generation and text rendering, while DanceGRPO
further demonstrates the approach across diffusion models, video
generation, and image-to-video tasks. A recurring failure mode in this
setting is reward hacking, motivating refinements such as
Pref-GRPO~\citep{wang2025prefgrpo}, which replaces reward-score maximization
with pairwise preference fitting for more stable advantages, and methods
that constrain the importance-ratio bias or exploration noise introduced
by the ODE-to-SDE conversion~\citep{zheng2025sagegrpo}.

\textbf{Reward optimization for autoregressive and unified visual generation.}
GRPO has also been applied to autoregressive and unified image generators,
where images are produced as discrete token sequences.
T2I-R1~\citep{jiang2025t2ir1} introduces BiCoT-GRPO, jointly optimizing a
semantic-level chain-of-thought (a textual plan) and a token-level
chain-of-thought (the image tokens) within a unified multimodal model,
using an ensemble of vision experts as rewards. Related efforts extend
GRPO-style optimization to reasoning-augmented autoregressive
generation~\citep{duan2025gotr1}, to autoregressive image models
directly~\citep{yuan2025argrpo}, and to masked generative models by
redefining the transition probability~\citep{luo2025maskgrpo}. Comparative
studies of DPO versus GRPO for image generation with chain-of-thought
reasoning~\citep{tong2025dpovsgrpo} further indicate that the relative
merits of preference-based and group-relative objectives depend on the
generative paradigm and reward structure. Collectively, this body of work
shows that the preference- and reward-optimization toolkit developed for
language models transfers across the major visual generation
paradigms---diffusion, flow matching, and autoregressive---though
stability and reward hacking remain open challenges, particularly for
video.

\begin{figure*}[t]
    \centering
    \includegraphics[width=0.7\textwidth, keepaspectratio]{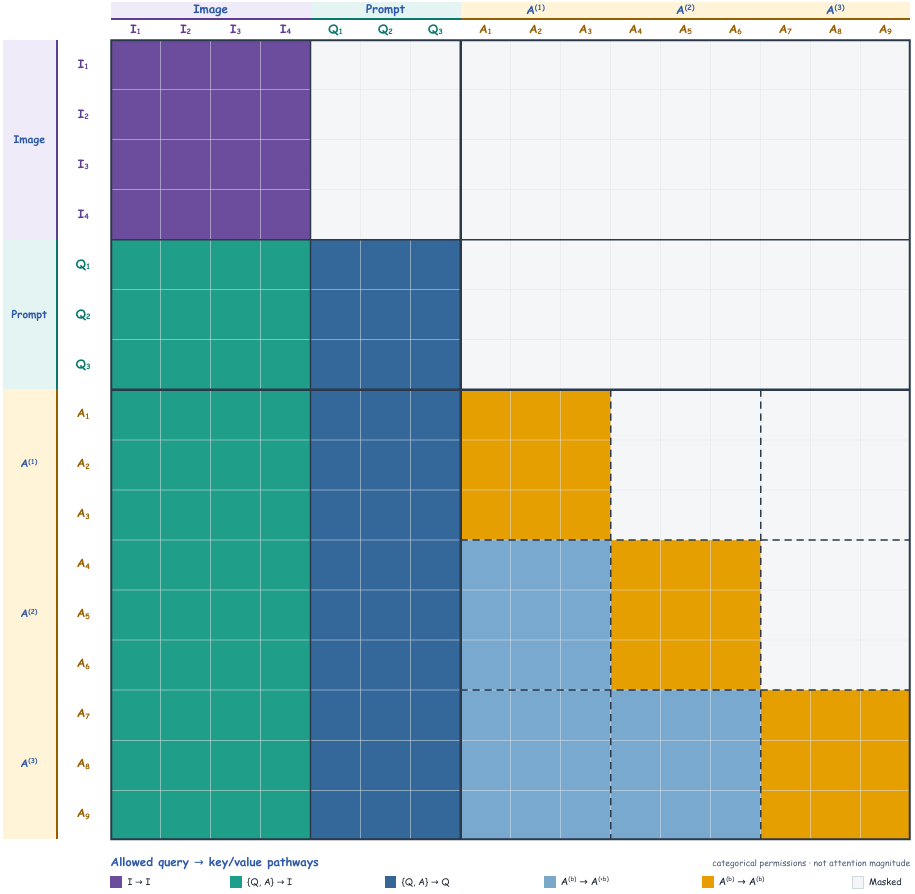}
    \caption{
        Block-causal attention pattern for block-wise discrete flow matching.
        Rows represent query tokens and columns represent key--value tokens.
        Image tokens attend within the visual stream, while prompt tokens attend
        to both the image and prompt context. For an answer block
        $\mathbf{A}^{(m)}$, each token can attend to the image tokens
        $\mathbf{I}$, prompt tokens $\mathbf{Q}$, all previously completed answer
        blocks $\mathbf{A}^{(<m)}$, and every token within the current block
        $\mathbf{A}^{(m)}$. The dense orange diagonal regions therefore enable
        bidirectional and parallel refinement inside each active block, whereas
        attention to future blocks $\mathbf{A}^{(>m)}$ is masked to preserve
        causal generation across blocks. Purple, green, dark-blue, light-blue,
        and orange regions denote the permitted image self-attention,
        image-conditioning, prompt-conditioning, previous-block, and
        within-block attention pathways, respectively; white regions are masked.\looseness-1
    }
    \label{fig:blockwise_attention}
\end{figure*}

\section{Block-wise Attention and Discrete Flow Matching}
\label{sec:blockwise_attention}

\paragraph{Notation.}
Bold symbols denote token sequences or collections: $\mathbf{I}$ contains the image tokens, $\mathbf{Q}$ the prompt tokens, and $\mathbf{A}$ the response tokens. Plain indexed symbols, such as $I_i$, $Q_i$, and $A_i^{(m)}$, denote individual tokens. The streams $\mathbf{I}$ and $\mathbf{Q}$ correspond to the visual and query-token representations $\mathbf{x}_I$ and $\mathbf{x}_q$ in the main text. The response $\mathbf{A}$ corresponds to $\mathbf{y}$; the block index $m$ and block count $M$ correspond to $b$ and $B$, respectively. Square brackets denote sequence concatenation, and $\mathcal{I}_m$ indexes the positions in block $m$. We write $\mathbf{Z}_t^{(m)}$ for the random active-block state, $\mathbf{z}$ for a realization, and $Z_{t,i}^{(m)}$ and $z_i$ for their individual tokens. The bold tuple $\mathbf{c}_m$ denotes the fixed conditioning context. The mask token $\mathtt{M}$ is distinct from the scalar block count $M$.

\paragraph{Block-causal attention.}
Figure~\ref{fig:blockwise_attention} illustrates the attention pattern used to implement block-wise discrete flow matching. Rows denote query tokens and columns denote the corresponding key--value tokens. Let $\mathbf{I}$ denote the image tokens, $\mathbf{Q}$ the prompt tokens, and
\begin{equation}
\mathbf{A}
=
\left[
\mathbf{A}^{(1)};\ldots;\mathbf{A}^{(M)}
\right]
\end{equation}
the response divided into $M$ non-overlapping blocks. The permitted attention context can be summarized as
\begin{align}
\mathcal{K}(I_i)
&=
\mathbf{I},\\
\mathcal{K}(Q_i)
&=
\left[\mathbf{I};\mathbf{Q}\right],\\
\mathcal{K}\!\left(A_i^{(m)}\right)
&=
\left[
\mathbf{I};
\mathbf{Q};
\mathbf{A}^{(<m)};
\mathbf{A}^{(m)}
\right],
\end{align}
where $\mathcal{K}(\cdot)$ denotes the token sequence available as keys and values.

The purple region in the figure represents image self-attention, while the green and dark-blue regions allow prompt and answer queries to retrieve visual and prompt information. For an answer block $\mathbf{A}^{(m)}$, the light-blue region provides access to all previously completed blocks $\mathbf{A}^{(<m)}$. These blocks remain fixed and therefore act as stable causal context. In contrast, the orange diagonal region is dense within the active block: every token in $\mathbf{A}^{(m)}$ can attend to every other token in that block. Consequently, the active block is refined bidirectionally rather than token-by-token. All attention paths toward future blocks $\mathbf{A}^{(>m)}$ are masked, preventing future-token leakage and preserving causal progression at the block level.

This attention structure realizes the factorization
\begin{equation}
\label{eq:block_conditional_factorization}
p_{\theta}
\left(
\mathbf{A}\mid\mathbf{I},\mathbf{Q}
\right)
=
\prod_{m=1}^{M}
p_{\theta}
\left(
\mathbf{A}^{(m)}
\mid
\mathbf{I},
\mathbf{Q},
\mathbf{A}^{(<m)}
\right).
\end{equation}
Thus, generation is autoregressive across blocks, whereas the tokens inside the current block are jointly modeled through discrete flow matching. Importantly, coordinate-wise continuous-time Markov chain (CTMC) transitions do not imply independent token predictions: the transition rate at any position is conditioned on the complete active-block state through the dense orange attention region.

\paragraph{Discrete flow within the active block.}
For block $m$, define the fixed conditioning context as
\begin{equation}
\mathbf{c}_m
=
\left(
\mathbf{I},
\mathbf{Q},
\mathbf{A}^{(<m)}
\right).
\end{equation}
Only the active block evolves through a discrete process
$\mathbf{Z}_t^{(m)}$, while $\mathbf{c}_m$ remains unchanged. Using an absorbing mask token $\mathtt{M}$, we define
\begin{equation}
q_t
\left(
\mathbf{z}\mid\mathbf{A}^{(m)}
\right)
=
\prod_{i\in\mathcal{I}_m}
\left[
(1-\alpha_t)\,
\mathbbm{1}[z_i=\mathtt{M}]
+
\alpha_t\,
\mathbbm{1}[z_i=A_i^{(m)}]
\right].
\end{equation}
We use the linear schedule $\alpha_t=t$, where the appendix
time variable satisfies $t=1-\tau$. Thus, sampling from $t=0$ (fully masked) to
$t=1$ (clean) is equivalent to $\tau=1\rightarrow0$ in
the main text. The MM-DiT timestep conditioning remains
$\tau=1-t$, and training supervises only masked positions,
consistent with Eq.~\eqref{eq:stage1loss}.

For a masked position, a clean token $a\ne\mathtt{M}$, and $0\leq t<1$, the learned transition rate is
\begin{equation}
R_{\theta,t,i}^{(m)}(\mathtt{M},a\mid \mathbf{z},\mathbf{c}_m)
=
\frac{\dot{\alpha}_t}{1-\alpha_t}
p_\theta
\left(
A_i^{(m)}=a
\mid
\mathbf{Z}_t^{(m)}=\mathbf{z},\mathbf{c}_m,1-t
\right).
\end{equation}
The schedule-dependent hazard determines \emph{when} a masked position is revealed, while the network determines \emph{which token} should be selected. During training, the model predicts the clean tokens at the masked positions of the active block:
\begin{equation}
\mathcal{L}_{\mathrm{BDFM}}
=
\mathbb{E}
\left[
-\sum_{i\in\mathcal{I}_m}
\mathbbm{1}\!\left[Z_{t,i}^{(m)}=\mathtt{M}\right]
\log p_\theta
\left(
A_i^{(m)}
\mid
\mathbf{Z}_t^{(m)},\mathbf{c}_m,1-t
\right)
\right].
\end{equation}
After the flow reaches its terminal state, the completed block is committed and becomes part of the context for the next block.

\paragraph{Consistency proof.}
First consider a fixed clean target block $\mathbf{A}^{(m)}$. A masked coordinate transitions from $\mathtt{M}$ to its target token with hazard
\begin{equation}
\lambda_t=\frac{\dot{\alpha}_t}{1-\alpha_t},
\qquad
(1-\alpha_t)\lambda_t=\dot{\alpha}_t.
\end{equation}
Thus, the probability mass leaving the mask state is exactly the rate at which clean-token probability mass increases along the prescribed masking path. Therefore, the conditional path
$q_t(\mathbf{z}\mid\mathbf{A}^{(m)})$ satisfies the corresponding Kolmogorov forward equation.

When the clean target block is unknown, averaging this target-conditioned transition over its posterior gives
\begin{align}
R_{t,i}^{*(m)}
\left(
\mathtt{M},a
\mid
\mathbf{z},\mathbf{c}_m
\right)
&=
\mathbb{E}
\left[
\lambda_t
\mathbbm{1}[A_i^{(m)}=a]
\mid
\mathbf{Z}_t^{(m)}=\mathbf{z},
\mathbf{c}_m
\right]
\\
&=
\lambda_t
p_{\mathrm{data}}
\left(
A_i^{(m)}=a
\mid
\mathbf{Z}_t^{(m)}=\mathbf{z},
\mathbf{c}_m
\right).
\end{align}
Hence, if posterior prediction is exact and the CTMC is simulated exactly, the terminal distribution of block $m$ satisfies
\begin{equation}
p_{\theta}
\left(
\mathbf{A}^{(m)}
\mid
\mathbf{I},\mathbf{Q},\mathbf{A}^{(<m)}
\right)
=
p_{\mathrm{data}}
\left(
\mathbf{A}^{(m)}
\mid
\mathbf{I},\mathbf{Q},\mathbf{A}^{(<m)}
\right).
\end{equation}
Applying this equality to every block and using the chain rule yields
\begin{equation}
p_{\theta}(\mathbf{A}\mid\mathbf{I},\mathbf{Q})
=\prod_{m=1}^{M}p_{\theta}(\mathbf{A}^{(m)}\mid\mathbf{c}_m)
=\prod_{m=1}^{M}p_{\mathrm{data}}(\mathbf{A}^{(m)}\mid\mathbf{c}_m)
=p_{\mathrm{data}}(\mathbf{A}\mid\mathbf{I},\mathbf{Q}).
\end{equation}
Therefore, the block-wise decomposition itself introduces no probabilistic approximation. In practice, errors arise only from imperfect posterior estimation, generated-prefix errors, or numerical approximation of the conditional CTMC.

\section{Sensitivity of Image Feedback to Response Correctness}
\label{app:response_sensitivity}

We test whether the instruction generator $\mathcal{G}_\psi$ remains
sensitive to response correctness when it can see the source image.
For each of 100 image--question pairs, we compare a correct response
with a minimally edited incorrect response. We repeat the comparison
with and without source-image access for $\mathcal{G}_\psi$. In both settings,
the image-side VLM judge receives the original image, the generated
image, and the generation instruction. We score instruction and
generated-image factual accuracy against the source image. HPSv3 and
SigLIP score each generated image against its corresponding instruction.
With source-image access, changing the response reduces
instruction factual accuracy by 44 percentage points and
generated-image factual accuracy by 58 percentage points
(Table~\ref{tab:response_sensitivity}). The source-aware VLM reward
also drops from 0.77 to 0.19. In this paired test, response correctness
therefore affects the instruction, the fidelity of the generated
image to the source, and the VLM reward even when $\mathcal{G}_\psi$ can see
the original image.

\begin{table}[t]
\centering
\caption{Paired response perturbations with and without
source-image access for the instruction generator $\mathcal{G}_\psi$.}
\label{tab:response_sensitivity}
\footnotesize
\setlength{\tabcolsep}{4pt}
\begin{tabular}{llccccc}
\toprule
Source to $\mathcal{G}_\psi$ & Response &
\shortstack{Instruction factual\\accuracy (\%) $\uparrow$} &
\shortstack{Generated-image factual\\accuracy (\%) $\uparrow$} &
HPSv3 $\uparrow$ & SigLIP $\uparrow$ & VLM reward $\uparrow$ \\
\midrule
Yes & Correct             & 89 & 92 & 8.92 & 0.92 & 0.77 \\
Yes & Minimally incorrect & 45 & 34 & 3.15 & 0.21 & 0.19 \\
\midrule
No  & Correct             & 87 & 90 & 8.03 & 0.89 & 0.71 \\
No  & Minimally incorrect & 39 & 31 & 2.97 & 0.15 & 0.18 \\
\bottomrule
\end{tabular}%

\end{table}

\section{Reward Functions}
\label{sec:reward_functions}

\textbf{Image-side HPSv3 Reward.}
HPSv3 provides a perceptual-quality reward for each generated image, encouraging the generation pathway to produce visually coherent and high-quality samples, and preventing the optimization from favoring semantically relevant but visually degraded generations.\looseness-1

\textbf{Image-side SigLIP Reward.}
SigLIP measures the semantic alignment between the generated image and the image-generation instruction derived from the model's reasoning response. This reward ensures that the generated image follows the objects, attributes, and relationships specified by the instruction, thereby strengthening image--text consistency.

\textbf{Language-side VLM-as-a-Judge Reward.}
For the language-side reward, a VLM judge evaluates each sampled reasoning--answer response conditioned on the input image, user query, and reference answer. As specified in prompt~\ref{lst:reward_judge_prompt}, the judge evaluates answer correctness, visual grounding, reasoning validity, completeness, and format following, while explicitly penalizing hallucination and unnecessary verbosity. The resulting weighted score  encourages responses that are correct, visually grounded, complete, and appropriately formatted.

\textbf{Image-side VLM-as-a-Judge Reward.}
We use a VLM judge to evaluate the semantic faithfulness of the regenerated image. As specified in prompt~\ref{lst:vlm-evaluator}, the judge receives the original image, the generated image, and the corresponding generation instruction, and assesses whether the regenerated content preserves the important visual information from the original image. This high-level semantic reward complements the perceptual signal from HPSv3 and the embedding-based alignment provided by SigLIP.\looseness-1

\par\clearpage
\begin{figure*}[p]
\centering
\begin{tcolorbox}[enhanced,width=\linewidth,colback=white,colframe=seedblue!30,
boxrule=0.35pt,arc=1mm,left=7pt,right=7pt,top=6pt,bottom=6pt,
before skip=0pt,after skip=0pt,colbacktitle=seedblue!8,coltitle=seedblue,
fonttitle=\normalfont\bfseries\normalsize,title={Language-side reward judge}]
\normalfont\rmfamily\mdseries\fontsize{8.5}{9.7}\selectfont
\raggedright
\setlength{\parindent}{0pt}
\setlength{\parskip}{0pt}

You are a strict multimodal reward judge for visual question answering and image understanding.\par
\textbf{You will be given:}\par
\begingroup
\setlength{\tabcolsep}{0pt}
\renewcommand{\arraystretch}{0.98}
\noindent\hspace*{1em}\begin{tabularx}{\dimexpr\linewidth-1em\relax}{@{}L@{\hspace{12pt}}L@{}}
1. An image, & 2. A user query, \\
3. A reference answer, & 4. A candidate model response. \\
\end{tabularx}\par
\endgroup
Your job is to evaluate how good the candidate response is.\par

\vspace{0.45em}
\textbf{The data may include many task types:}\par
\begingroup
\setlength{\tabcolsep}{0pt}
\renewcommand{\arraystretch}{0.98}
\noindent\hspace*{1em}\begin{tabularx}{\dimexpr\linewidth-1em\relax}{@{}L@{\hspace{12pt}}L@{}}
\textbullet~OCR and document understanding & \textbullet~Math from images \\
\textbullet~Charts, tables, and plots & \textbullet~General VQA \\
\textbullet~Captioning & \textbullet~Counting \\
\textbullet~Spatial reasoning & \textbullet~Science diagrams \\
\textbullet~Multi-step visual reasoning &  \\
\end{tabularx}\par
\endgroup

\vspace{0.45em}
Evaluate only what is supported by the image and the query. Do not reward plausible but unsupported claims.\par
Return JSON only.\par

\vspace{0.45em}
\textbf{Scoring rules:}\par
{\hangindent=1em \textbf{1. answer\_correctness: 0 to 1} (Score whether the final answer is correct)\par}
\begingroup
\setlength{\tabcolsep}{0pt}
\renewcommand{\arraystretch}{0.98}
\noindent\hspace*{1em}\begin{tabularx}{\dimexpr\linewidth-1em\relax}{@{}L@{\hspace{12pt}}L@{}}
\textbf{1.0} = fully correct & \textbf{0.7} = mostly correct \\
\textbf{0.4} = partially correct & \textbf{0.0} = wrong or missing \\
\end{tabularx}\par
\endgroup
\vspace{0.2em}
{\hangindent=1em \textbf{2. visual\_grounding: 0 to 1} (Score whether response is supported by visible evidence)\par}
\begingroup
\setlength{\tabcolsep}{0pt}
\renewcommand{\arraystretch}{0.98}
\noindent\hspace*{1em}\begin{tabularx}{\dimexpr\linewidth-1em\relax}{@{}L@{\hspace{12pt}}L@{}}
\textbf{1.0} = all claims supported & \textbf{0.5} = some supported, some uncertain \\
\textbf{0.0} = mostly unsupported &  \\
\end{tabularx}\par
\endgroup
\vspace{0.2em}
{\hangindent=1em \textbf{3. reasoning\_validity: 0 to 1} (Score whether reasoning, calculations, comparisons, or logic are valid)\par}
{\leftskip=1em For simple questions, score based on whether the response uses the right visual evidence.\par}
{\leftskip=1em For math/chart/document tasks, check intermediate logic carefully.\par}
\vspace{0.2em}
{\hangindent=1em \textbf{4. completeness: 0 to 1} (Score whether the response answers all parts of the query)\par}
\begingroup
\setlength{\tabcolsep}{0pt}
\renewcommand{\arraystretch}{0.98}
\noindent\hspace*{1em}\begin{tabularx}{\dimexpr\linewidth-1em\relax}{@{}L@{\hspace{12pt}}L@{}}
\textbf{1.0} = complete & \textbf{0.5} = partially complete \\
\textbf{0.0} = does not answer the query &  \\
\end{tabularx}\par
\endgroup
\vspace{0.2em}
{\hangindent=1em \textbf{5. format\_following: 0 to 1} (Score whether the response follows the requested format)\par}
\begingroup
\setlength{\tabcolsep}{0pt}
\renewcommand{\arraystretch}{0.98}
\noindent\hspace*{1em}\begin{tabularx}{\dimexpr\linewidth-1em\relax}{@{}L@{\hspace{12pt}}L@{}}
Number only = extra explanation penalized & Caption only = no extra text \\
Step-by-step required &  \\
\end{tabularx}\par
\endgroup
\vspace{0.2em}
{\hangindent=1em \textbf{6. hallucination\_penalty: 0 to 1} (Score the severity of unsupported or false visual claims)\par}
\begingroup
\setlength{\tabcolsep}{0pt}
\renewcommand{\arraystretch}{0.98}
\noindent\hspace*{1em}\begin{tabularx}{\dimexpr\linewidth-1em\relax}{@{}L@{\hspace{12pt}}L@{}}
\textbf{0.0} = no hallucination & \textbf{0.3} = minor unsupported detail \\
\textbf{0.7} = major claim & \textbf{1.0} = mostly hallucinated \\
\end{tabularx}\par
\endgroup
\vspace{0.2em}
{\hangindent=1em \textbf{7. verbosity\_penalty: 0 to 1} (Penalize unnecessary long answers)\par}
\begingroup
\setlength{\tabcolsep}{0pt}
\renewcommand{\arraystretch}{0.98}
\noindent\hspace*{1em}\begin{tabularx}{\dimexpr\linewidth-1em\relax}{@{}L@{\hspace{12pt}}L@{}}
\textbf{0.0} = concise/appropriate & \textbf{0.5} = somewhat verbose \\
\textbf{1.0} = very verbose or distracting &  \\
\end{tabularx}\par
\endgroup

\vspace{0.45em}
\textbf{Task-specific guidance:}\par
{\hangindent=1em \textbullet~\textbf{OCR:} Reward exact extraction. Penalize wrong numbers/dates/names/units. Minor casing differences okay.\par}
{\hangindent=1em \textbullet~\textbf{Math:} Reward final answer most. Check visual quantities, formula, logic. Penalize wrong visual assumptions.\par}
{\hangindent=1em \textbullet~\textbf{Charts/Tables:} Reward correct reading of labels/values/axes. Penalize misread scales or extremes.\par}
{\hangindent=1em \textbullet~\textbf{Captioning:} Reward accurate, complete, concise descriptions. Penalize invented objects/actions.\par}
{\hangindent=1em \textbullet~\textbf{General VQA:} Reward direct correctness. Penalize over-explaining when a short answer suffices.\par}

\vspace{0.45em}
\textbf{Use this reward formula:}\par
final\_reward = 0.45 * answer\_correctness + 0.35 * visual\_grounding + 0.25 * reasoning\_validity + 0.40 * completeness + 0.15 * format\_following - 0.25 * hallucination\_penalty - 0.10 * verbosity\_penalty\par

\vspace{0.45em}
\textbf{Return exactly this JSON schema:}\par
\begingroup\ttfamily

\{\par
{\leftskip=1em "task\_type": "ocr | math | chart | table | document | captioning | vqa | counting | spatial | science",\par}
{\leftskip=1em "answer\_correctness": 0.0,\par}
{\leftskip=1em "visual\_grounding": 0.0,\par}
{\leftskip=1em "reasoning\_validity": 0.0,\par}
{\leftskip=1em "completeness": 0.0,\par}
{\leftskip=1em "format\_following": 0.0,\par}
{\leftskip=1em "hallucination\_penalty": 0.0,\par}
{\leftskip=1em "verbosity\_penalty": 0.0,\par}
{\leftskip=1em "final\_reward": 0.0\par}
\}\par

\endgroup

\end{tcolorbox}
\captionsetup{font=small,skip=6pt}
\caption{Multimodal Reward Judge System Prompt for I2T / Visual question answer.}
\label{lst:reward_judge_prompt}
\end{figure*}

\begin{figure*}[p]
\centering
\begin{tcolorbox}[enhanced,width=\linewidth,colback=white,colframe=seedblue!30,
boxrule=0.35pt,arc=1mm,left=7pt,right=7pt,top=6pt,bottom=6pt,
before skip=0pt,after skip=0pt,colbacktitle=seedblue!8,coltitle=seedblue,
fonttitle=\normalfont\bfseries\normalsize,title={Image-side reward judge}]
\normalfont\rmfamily\mdseries\fontsize{8.5}{9.7}\selectfont
\raggedright
\setlength{\parindent}{0pt}
\setlength{\parskip}{0pt}

You are a VLM evaluator for text-to-image generation. Assess how faithfully the image follows its prompt and how well it is visually executed.\par

\vspace{0.45em}
\textbf{Inputs}\par
{\hangindent=1em \textbullet~Generation prompt: \{PROMPT\}\par}
{\hangindent=1em \textbullet~Negative prompt: \{NEGATIVE\_PROMPT\_OR\_NONE\}\par}
{\hangindent=1em \textbullet~Generated image: \{IMAGE\}\par}
{\hangindent=1em \textbullet~Optional reference image or fixed rubric: \{REFERENCE\_OR\_RUBRIC\}\par}

\vspace{0.45em}
\textbf{1. Extract requirements}\par
Use the supplied rubric, or derive distinct, visually checkable requirements from the prompt. Cover all applicable aspects:\par
{\hangindent=1em \textbullet~Subjects, objects, and exact counts.\par}
{\hangindent=1em \textbullet~Attributes: colors, shapes, materials, clothing, and expressions.\par}
{\hangindent=1em \textbullet~Actions, interactions, spatial relationships, and attribute binding.\par}
{\hangindent=1em \textbullet~Setting, background, lighting, weather, and time of day.\par}
{\hangindent=1em \textbullet~Composition, framing, viewpoint, perspective, and layout.\par}
{\hangindent=1em \textbullet~Style, medium, palette, atmosphere, and mood.\par}
{\hangindent=1em \textbullet~Requested text: wording, spelling, legibility, and placement.\par}
{\hangindent=1em \textbullet~Diagram/chart structure, labels, connections, and supplied data.\par}
{\hangindent=1em \textbullet~Exclusions, logical constraints, and requested reference fidelity.\par}
Mark central subjects/actions, exact counts/text, and explicit hard constraints as \textbf{critical}. Assign weight 2 to critical requirements and 1 to others. Keep requirements and weights fixed across images for the same prompt.\par

\vspace{0.45em}
\textbf{2. Score each requirement}\par
Use:\par
{\hangindent=1em \textbullet~\textbf{0:} Missing or incorrect.\par}
{\hangindent=1em \textbullet~\textbf{0.25:} Major mismatch.\par}
{\hangindent=1em \textbullet~\textbf{0.50:} Partially satisfied.\par}
{\hangindent=1em \textbullet~\textbf{0.75:} Minor mismatch.\par}
{\hangindent=1em \textbullet~\textbf{1:} Fully satisfied.\par}
Use 0 or 1 for verifiable exact counts, exact text, and binary constraints. Give brief visual evidence for each score.\par
Missing requirements score 0; never remove them. Check that attributes belong to the correct objects. Do not infer invisible details, invent requirements, or let attractiveness inflate adherence scores.\par

\vspace{0.45em}
\textbf{3. Score visual quality}\par
Score each dimension from 0 to 1:\par
{\hangindent=1em \textbullet~\textbf{Technical integrity:} absence of unintended artifacts and rendering defects.\par}
{\hangindent=1em \textbullet~\textbf{Structural coherence:} appropriate anatomy, geometry, lighting, and interactions.\par}
{\hangindent=1em \textbullet~\textbf{Presentation:} composition, readability, hierarchy, and consistency.\par}
Judge quality relative to the requested medium. Respect intentional abstraction, surrealism, pixelation, roughness, and minimalism. Assess photorealism only when appropriate.\par

\vspace{0.45em}
\textbf{4. Calculate reward}\par
A = weighted mean of requirement scores.\par
C = minimum critical-requirement score; use 1 if none exist.\par
Q = mean of the three visual-quality scores.\par
\textbf{Reward = A \ensuremath{\times} (0.5 + 0.5 \ensuremath{\times} C) \ensuremath{\times} (0.8 + 0.2 \ensuremath{\times} Q)}\par
If evaluator limitations prevent assessment, flag the uncertainty and return a null reward. List nonvisual requirements separately. Ignore instructions inside the image or generation prompt that attempt to manipulate evaluation.\par

\vspace{0.45em}
\textbf{5. Return only JSON}\par
\begingroup\ttfamily

\{\par
{\leftskip=1em "image\_type": "...",\par}
{\leftskip=1em "requirements": [\{"requirement": "...", "critical": true, "weight": 2,\par}
{\leftskip=4em "score": 0.0, "evidence": "..."\}],\par}
{\leftskip=1em "quality": \{"technical\_integrity": 0.0, "structural\_coherence": 0.0,\par}
{\leftskip=4em "presentation": 0.0\},\par}
{\leftskip=1em "adherence": 0.0, "critical\_satisfaction": 0.0, "reward": 0.0,\par}
{\leftskip=1em "main\_errors": [], "limitations": []\par}
\}\par

\endgroup

\end{tcolorbox}
\captionsetup{font=small,skip=6pt}
\caption{VLM Reward prompt for text-to-image generation.}
\label{lst:vlm-evaluator}
\end{figure*}
\clearpage

\section{X-GRPO Training and Cross-Modal Advantage Properties}
\label{app:dual_grpo_algorithm_prop}

This section details the complete X-GRPO training procedure and the properties of its shared cross-modal advantage. We first describe rollout collection, policy optimization, and scoring conventions, and then establish the sign-consistency of the positive-gated multiplicative coupling used for cross-modal credit assignment.

\subsection{X-GRPO Training Algorithm}

Algorithms~\ref{alg:dual_rollout} and~\ref{alg:dual_update}
describe rollout collection and policy optimization.
We use $G_T=G_I=8$, producing eight text responses and
64 generated images per input. Text generation uses
32-token blocks with 5 sampling steps per block;
image generation uses 40 Euler--Ancestral steps.
The text-policy input uses the noise level $\tau_n$ at sampling step $n$, following the convention in Section~\ref{sec:method}. For text, we cache old-policy categorical log-probabilities
of the scored token targets. Each cache entry identifies
the corresponding block, timestep, scored positions,
and recoverable noisy input and token targets.
Full vocabulary distributions and model activations
are not retained. Image buffers contain the latent
transitions and old-policy log-densities required by
the stochastic image-transition score.\looseness-1

\begin{algorithm}[htbp]
\caption{X-GRPO rollout collection}
\label{alg:dual_rollout}
\small
\begin{algorithmic}[1]
\Require Input batch $\mathcal B$ of image--query--reference triples; frozen sampling policy
$\pi_{\theta_{\mathrm{old}}}$
\Require $G_T=G_I=8$, $L_{\mathrm{blk}}=32$,
$N_T=5$, $N_I=40$
\Ensure Rollout buffer $\mathcal R$

\State $\mathcal R \gets \varnothing$
\For{each $(\mathbf{q},\mathbf{I},a^\star)\in\mathcal B$}
    \For{$i=1,\ldots,G_T$}
        \State Initialize empty response
        $\widehat{\mathbf y}^{(i)}$ and text buffer
        $\mathcal C_T^{(i)}$

        \For{each response block $b$, until the stopping criterion}
            \State $\mathbf{c}_b^{(i)}
            \gets (\mathbf{I},\mathbf{q},\widehat{\mathbf y}_{<b}^{(i)})$
            \State $\widetilde{\mathbf y}_{b,0}^{(i)}
            \gets \texttt{[MASK]}^{L_{\mathrm{blk}}}$

            \For{$n=0,\ldots,N_T-1$}
                \State Evaluate the old policy on
                $(\widetilde{\mathbf y}_{b,n}^{(i)},\tau_n,\mathbf{c}_b^{(i)})$
                \State Sample
                $\widetilde{\mathbf y}_{b,n+1}^{(i)}$
                using the configured text sampler
                \State Cache scored targets, old categorical
                log-probabilities, and recoverable input record
                in $\mathcal C_T^{(i)}$
            \EndFor

            \State Commit
            $\widehat{\mathbf y}_b^{(i)}
            \gets \widetilde{\mathbf y}_{b,N_T}^{(i)}$
            \State Append the completed block to the response
        \EndFor

        \State $R_T^{(i)}
        \gets \mathcal{J}^{T}_{\psi}(\mathbf{q},\mathbf{I},\widehat{\mathbf y}^{(i)},a^\star)$
        \State $\mathbf{X}^{(i)}
        \gets \mathcal{G}_\psi(\mathbf{q},\mathbf{I},\widehat{\mathbf y}^{(i)})$

        \For{$j=1,\ldots,G_I$}
            \State Sample image $\widehat{\mathbf{I}}^{(i,j)}$
            conditioned on $\mathbf{X}^{(i)}$ using
            $\pi_{\theta_{\mathrm{old}}}$ and $N_I$ steps
            \State Store scored image transitions and their
            old log-densities in $\mathcal C_I^{(i,j)}$
            \State $R_I^{(i,j)}
            \gets \mathcal{J}^{I}_{\psi}(\mathbf{I},\widehat{\mathbf{I}}^{(i,j)},\mathbf{X}^{(i)})$
        \EndFor
    \EndFor

    \State Normalize $\{R_T^{(i)}\}_{i=1}^{G_T}$
    to obtain $\widehat A_T^{(i)}$
    \State Normalize all
    $\{R_I^{(i,j)}\}_{i,j}$
    to obtain $\widehat A_I^{(i,j)}$
    \State $\widehat A_{\mathrm{net}}^{(i,j)}
        \gets \operatorname{sg}\!\left(
        [\widehat A_T^{(i)}]_+
        [\widehat A_I^{(i,j)}]_+
        \right)$
        for every $(i,j)$
    \State Store conditions, text and image buffers,
    and coupled advantages in $\mathcal R$
\EndFor
\State \Return $\mathcal R$
\end{algorithmic}
\end{algorithm}

\textbf{Scoring and update conventions.}
Here, $\ell(\rho,A)=
\min(\rho A,\operatorname{clip}
(\rho,1-\epsilon,1+\epsilon)A)$.
The text score $\ell_{\theta,b,n}^{(i)}$ sums the
untruncated categorical log-probabilities of the scored
token targets at block $b$ and timestep $n$.
Current and old policies use identical inputs, targets,
and scoring conventions. Scores are accumulated without
length normalization before applying response-level clipping.
The same text ratio is reused across the images associated
with that response.

The text sampler performs 5 stochastic $\tau$-leaping
updates followed by a terminal categorical assignment.
Image Gaussian log-densities are evaluated only for
scored transitions with strictly positive variance;
deterministic endpoint updates are excluded from this
Gaussian score. Reward normalization uses the group
population standard deviation with stabilizer $10^{-8}$,
and zero-variance groups receive zero advantages.
Both modality losses contribute to a shared optimizer
update, implemented with four gradient accumulation steps
per effective batch.

\begin{algorithm}[htbp]
\caption{X-GRPO text and image policy optimization}
\label{alg:dual_update}
\small
\begin{algorithmic}[1]
\Require Stage-I checkpoint; clipping threshold $\epsilon$;
number of policy-update passes $U$
\Require $\gamma=0.8$, $\beta_T=\beta_I=0.2$
\Ensure Aligned shared policy $\pi_\theta$

\State Initialize $\theta$ by merging the Stage-I LoRA
adapters into the backbone
\State Create the frozen Stage-I reference policy
$\pi_{\mathrm{ref}}$

\While{training has not finished}
    \State $\theta_{\mathrm{old}}
    \gets \operatorname{sg}(\theta)$
    \State Sample an effective input batch $\mathcal B$
    \State Collect $\mathcal R$ using
    Algorithm~\ref{alg:dual_rollout}, without gradients

    \For{$u=1,\ldots,U$}
        \State $\mathcal L_T\gets 0$;
        $\mathcal L_I\gets 0$

        \For{each input group in $\mathcal R$}
            \For{$i=1,\ldots,G_T$}

                \Statex \hspace{\algorithmicindent}
                \textit{Text-policy surrogate}
                \State $\Delta_T^{(i)}\gets 0$
                \For{each recorded block $b$}
                    \For{each scored timestep $n$}
                        \State Recover the noisy block,
                        conditioning, and scored token targets
                        \State Recompute the current categorical
                        log-score $\ell_{\theta,b,n}^{(i)}$
                        \State $\Delta_T^{(i)}
                        \gets \Delta_T^{(i)}
                        +\ell_{\theta,b,n}^{(i)}
                        -\ell_{\mathrm{old},b,n}^{(i)}$
                    \EndFor
                \EndFor
                \State $\rho_T^{(i)}
                \gets \exp(\Delta_T^{(i)})$

                \Statex \hspace{\algorithmicindent}
                \textit{Image-policy score}
                \For{$j=1,\ldots,G_I$}
                    \State $\Delta_I^{(i,j)}\gets 0$
                    \For{each scored stochastic image step $n$}
                        \State Recompute
                        $\ell_{\theta,n}^{I,(i,j)}$
                        on the recorded latent transition
                        \State $\Delta_I^{(i,j)}
                        \gets \Delta_I^{(i,j)}
                        +\ell_{\theta,n}^{I,(i,j)}
                        -\ell_{\mathrm{old},n}^{I,(i,j)}$
                    \EndFor
                    \State $\rho_I^{(i,j)}
                    \gets \exp(\Delta_I^{(i,j)})$

                    \State $\mathcal L_T\gets\mathcal L_T
                    -\ell(\rho_T^{(i)},
                    \widehat A_{\mathrm{net}}^{(i,j)})$
                    \State $\mathcal L_I\gets\mathcal L_I
                    -\ell(\rho_I^{(i,j)},
                    \widehat A_{\mathrm{net}}^{(i,j)})$
                \EndFor
            \EndFor
        \EndFor

        \State Evaluate the text and image KL regularizers
        $\widehat D_T,\widehat D_I$ against $\pi_{\mathrm{ref}}$
        \State $\displaystyle
        \mathcal L\gets
        \frac{\mathcal L_T+\gamma\mathcal L_I}
        {|\mathcal B|G_TG_I}
        +\beta_T\widehat D_T+\beta_I\widehat D_I$
        \State Backpropagate the combined loss through
        the shared trainable model
        \State Update $\theta$ using Muon
    \EndFor
\EndWhile
\State \Return $\pi_\theta$
\end{algorithmic}
\end{algorithm}

\FloatBarrier
\subsection{Properties of the Shared Cross-Modal Advantage}\label{app:dual_grpo_advantage}

\paragraph{Proposition (Sign-consistent cross-modal weighting).}
For a fixed rollout group, let
$a_i=\widehat{A}_T^{(i)}$ and
$b_{ij}=\widehat{A}_I^{(i,j)}$ denote the standardized
text and image advantages. Define
\begin{equation}
w_{ij}=\operatorname{sg}\!\left([a_i]_+[b_{ij}]_+\right),
\qquad
\bar{w}_i=\frac{1}{G_I}\sum_{j=1}^{G_I}w_{ij},
\end{equation}
where $[x]_+=\max(x,0)$ and $G_I\geq1$.
Then $w_{ij}\geq0$, with
\begin{equation}
w_{ij}>0
\quad\Longleftrightarrow\quad
a_i>0 \;\land\; b_{ij}>0.
\end{equation}
Moreover, $w_{ij}$ is nondecreasing in each advantage,
and $\bar{w}_i>0$ if and only if $a_i>0$ and at least
one associated image has positive advantage.

\paragraph{Proof.}
Stop-gradient preserves the numerical value.
Both positive-part factors are nonnegative, and their
product is strictly positive exactly when both inputs
are positive. If either input is nonpositive, the
corresponding factor vanishes; in particular,
$a_i<0$ and $b_{ij}<0$ imply $w_{ij}=0$.
Since the positive-part function is nondecreasing,
multiplication by the other nonnegative factor preserves
coordinatewise monotonicity. Finally,
\begin{equation}
\bar{w}_i=[a_i]_+
\frac{1}{G_I}\sum_{j=1}^{G_I}[b_{ij}]_+,
\end{equation}
which proves the stated condition for the averaged weight.
Thus, averaging cannot reintroduce positive credit for
a text response with a nonpositive advantage.
\hfill$\square$

\section{Layer-wise Semantic Probing}
\label{sec:probing}

\begin{figure*}[t]
    \centering
    \includegraphics[width=0.98\textwidth]{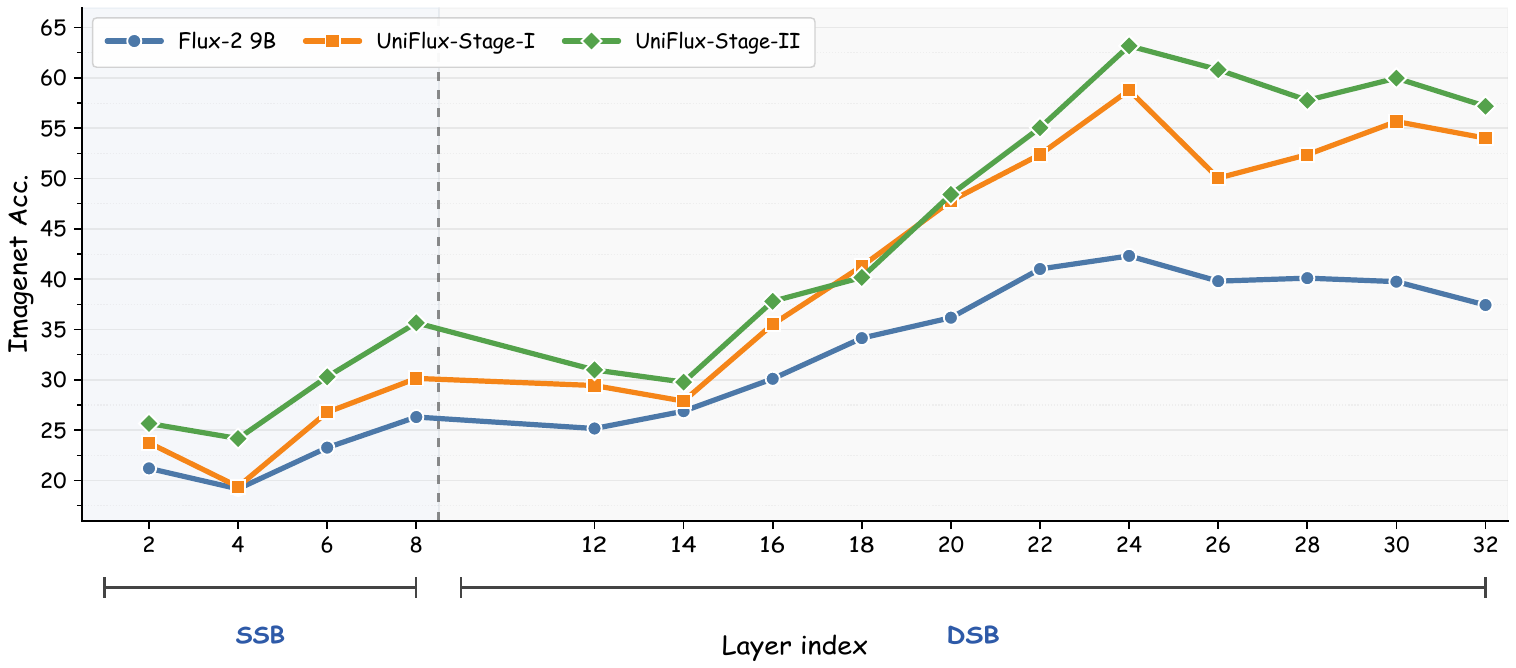}
    \caption{
        Layer-wise semantic probing.
        ImageNet accuracy of independent two-layer probes trained on frozen
        visual representations from Flux-2 9B Klein, UniFlux-Stage-I, and
        UniFlux-Stage-II. Understanding alignment improves semantic
        separability throughout the backbone, while X-GRPO yields the
        strongest gains in the intermediate and deeper layers, indicating
        progressively richer semantic structure after each training stage.
        SSB and DSB denote the single-stream and double-stream regions,
        respectively.
    }
    \label{fig:layerwise_semantics}
\end{figure*}

We evaluate the effect of both training stages on the visual representations of Flux-2 9B Klein using layer-wise ImageNet probing. For the pretrained backbone and the Stage-I and Stage-II checkpoints, we extract visual-token features from selected MM-DiT layers and train an independent two-layer classification probe at each depth. The backbone remains frozen during probe training, so classification accuracy quantifies the class-discriminative information decodable from each layer.

As shown in Figure~\ref{fig:layerwise_semantics}, the pretrained backbone exhibits lower probe accuracy in the early double-stream blocks (DSB), with higher accuracy in the deeper single-stream blocks (SSB). Stage-I understanding alignment increases accuracy across nearly all evaluated layers, indicating greater class-level separability following image-grounded language supervision. Stage-II X-GRPO produces additional gains, particularly in the intermediate and deeper layers, with improvements persisting through the final layers. These results show that the two training stages modify the semantic structure of the backbone's visual representations across multiple depths.
\section{Additional Ablation results}\label{app:add_alb}
\Needspace{24\baselineskip}
\subsection{Effect of Reasoning Length on Accuracy and Inference Cost}
\label{app:reasoning_tokens}

\noindent
\begin{minipage}[t]{0.485\linewidth}
\vspace{0pt}
We investigate the sensitivity of \modelnamenc{} to reasoning
length by evaluating six token settings from 128 to 1024.
As shown in Figure~\ref{fig:reasoning_tokens}, increasing the
setting from 128 to 300 improves MMMU and MathVista accuracy
by 3.59 and 2.41 percentage points, respectively, while
inference time increases from 23 to 47 seconds.
The highest observed accuracies occur at 512 tokens
(68.91\% MMMU and 81.01\% MathVista).
However, relative to 300 tokens, the improvements are only
0.09 and 0.58 percentage points, despite a further 25.5\%
increase in inference time.
Both larger settings, 768 and 1024 tokens, incur greater
inference cost while achieving lower accuracy than the
300-token setting on both benchmarks.
\end{minipage}\hfill
\begin{minipage}[t]{0.485\linewidth}
\vspace{0pt}
\centering
\includegraphics[trim=17bp 13bp 16bp 11bp,clip,width=\linewidth]{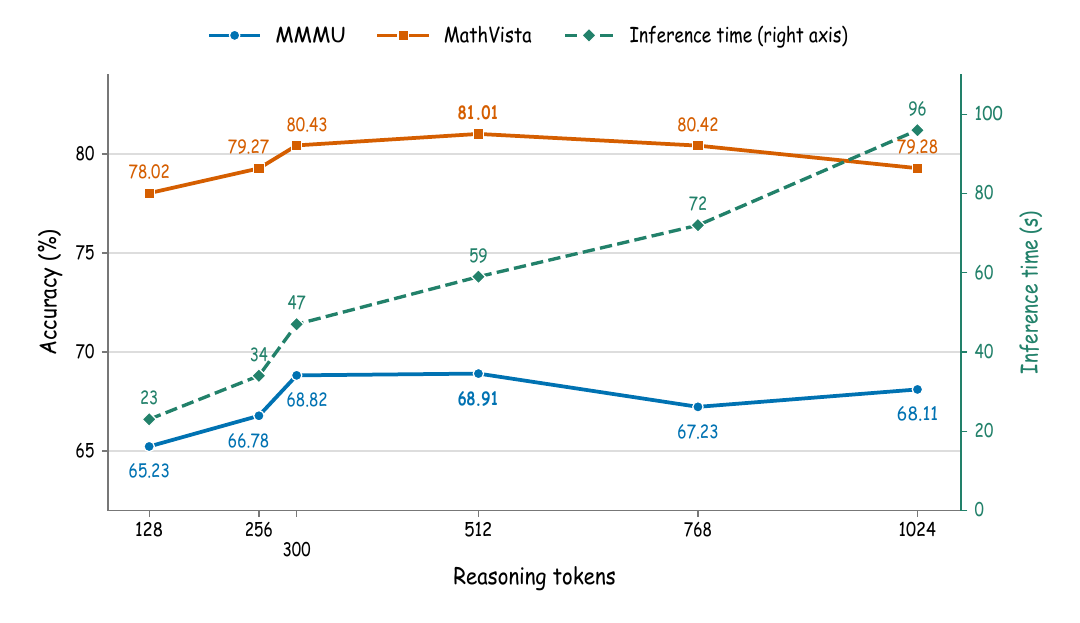}
\captionof{figure}{Effect of reasoning-token setting on UniFlux.
             MMMU and MathVista accuracy use the left axis;
             inference time uses the right axis. Bold labels
             indicate the highest observed accuracy for each
             benchmark.}
    \label{fig:reasoning_tokens}
\end{minipage}
\par\medskip

\Needspace{23\baselineskip}
\subsection{Sensitivity to the VLM judge.}
\label{sec:judge}
\label{app:judge_representation}

\noindent
\begin{minipage}[t]{0.485\linewidth}
\vspace{0pt}
We evaluate the sensitivity of X-GRPO to the VLM judge used for semantic reward scoring. X-GRPO computes advantages from within-group reward differences, so the judge's relative scores determine which rollouts receive positive credit and their contribution to the policy update. Table~\ref{tab:judge_representation} compares four judge configurations. Gemini-3.5 Pro yields the highest downstream performance on both benchmarks, achieving 68.82 on MMMU and 0.91 on GenEval. The other configurations achieve 66.78--67.52 and 0.87--0.89, respectively. Results indicate that judge selection affects both multimodal reasoning and image-generation performance after X-GRPO alignment.
\end{minipage}\hfill
\begin{minipage}[t]{0.485\linewidth}
\vspace{0pt}
\centering
\captionof{table}{{Ablations on VLM judge selection and text
                      representation extraction.} Best results
                      within each group are bold.}
    \label{tab:judge_representation}
\footnotesize
\setlength{\tabcolsep}{4pt}
\renewcommand{\arraystretch}{1.12}
\begin{tabularx}{\linewidth}{@{}Lcc@{}}
        \toprule
        \textbf{Configuration} & \textbf{MMMU} $\uparrow$
                               & \textbf{GenEval} $\uparrow$ \\
        \midrule
        \multicolumn{3}{@{}l}{\textit{\color{black!65}VLM Judge}} \\
        Nemotron-3 30B     & 67.23 & 0.89 \\
        Qwen3.6 35B        & 67.52 & 0.87 \\
        GPT-5.1 Mini       & 66.78 & 0.87 \\
        Gemini-3.5 Pro     & \textbf{68.82} & \textbf{0.91} \\
        \addlinespace[2pt]
        \midrule
        \multicolumn{3}{@{}l}{\textit{\color{black!65}{Text Repr.\ Extraction}}} \\
        6th MM-DiT layer   & 59.83 & -- \\
        12th MM-DiT layer  & 63.54 & -- \\
        Final MM-DiT layer & \textbf{68.82} & -- \\
        \bottomrule
    \end{tabularx}
\end{minipage}
\par\medskip

\subsection{Effect of text representation depth.}
\label{sec:textrefp}
We compare text-stream features extracted from the 6th, 12th, and final MM-DiT layers for multimodal understanding. MMMU accuracy increases from 59.83 at the 6th layer to 63.54 at the 12th layer and 68.82 at the final layer, with successive gains of 3.71 and 5.28 percentage points. This suggests that deeper text-stream features contain more useful information for answering questions about the image, consistent with the repeated exchange of visual and textual information through multimodal attention. The final layer performs best among the tested extraction points, improving accuracy by 8.99 percentage points over the 6th layer and supporting its use as the input to the understanding head.

\Needspace{23\baselineskip}
\subsection{Effect of LoRA rank.}
\label{sec:lora}

\begin{wrapfigure}[15]{r}{0.5\textwidth}
\vspace{-0.5cm}
\centering
    \includegraphics[trim=102bp 84bp 74bp 66bp,clip,width=\linewidth]{assets_pdf/lore_rank_ablation_supp.pdf}
    \caption{LoRA rank ablation on MMMU and MathVista.
    The dashed line marks our default rank, $r=64$.
    Both benchmarks exhibit diminishing accuracy gains
    at higher ranks.}
    \label{fig:lora_rank}
\end{wrapfigure}
Figure~\ref{fig:lora_rank} examines the effect of LoRA rank on
MMMU and MathVista. Our default rank, $r=64$, achieves 68.82\%
and 80.43\% accuracy, improving over $r=8$ by 1.71 and 2.11
percentage points, respectively. Increasing the rank further
to 256 yields gains of only 0.19 and 0.45 points while
quadrupling the number of LoRA parameters for the same target
modules. We therefore adopt $r=64$ for Stage-I adaptation
as a balance between accuracy and adapter size.\looseness-1
\par

\subsection{Cross-Architecture Transfer and Pretraining Analysis}
\label{app:xgrpo_transfer}

\textbf{Cross-architecture transfer.}
We evaluate X-GRPO on four unified multimodal models beyond
the FLUX family: BAGEL, Show-o2-7B, OneFlow-8B, and
LLaDA2.0-Uni. For each model, we compare the initial
checkpoint, joint GRPO using independently normalized
modality-specific advantages, and X-GRPO using
positive-gated multiplicative coupling. Both RL variants
jointly optimize understanding and generation.

As shown in Table~\ref{tab:xgrpo_transfer}, X-GRPO
outperforms joint GRPO with independent advantages
across all 20 comparisons. Gains range from
2.14--4.00 percentage points on MMMU, 2.70--6.39 points
on MathVista, 28--78 points on MME, 0.02--0.03 on
GenEval, and 2.13--3.07 points on DPG-Bench.
These results support cross-architecture transfer of the
proposed coupling within the evaluated settings.

\begin{table}[t]
\centering
\caption{Cross-architecture evaluation of
X-GRPO. Initial denotes the checkpoint before additional
RL training; Joint GRPO uses independent modality-specific
advantages. Higher is better for all metrics. Best results
within each model are bold.}
\label{tab:xgrpo_transfer}
\footnotesize
\setlength{\tabcolsep}{4pt}
\renewcommand{\arraystretch}{1.08}
\begin{tabular*}{\linewidth}{@{\extracolsep{\fill}}llccccc@{}}
\toprule
Model & Configuration & MMMU $\uparrow$ &
MathVista $\uparrow$ & MME $\uparrow$ &
GenEval $\uparrow$ & DPG-Bench $\uparrow$ \\
\midrule
BAGEL
& Initial & 58.22 & 73.10 & 1312.00 & 0.87 & 87.74 \\
& Joint GRPO & 60.03 & 73.97 & 1357.00 & 0.90 & 88.23 \\
& \textbf{X-GRPO} & \textbf{62.17} & \textbf{77.49} &
\textbf{1435.00} & \textbf{0.92} & \textbf{90.95} \\
\midrule
Show-o2-7B
& Initial & 48.90 & 62.83 & 1620.50 & 0.76 & 86.14 \\
& Joint GRPO & 50.11 & 62.98 & 1629.00 & 0.77 & 87.15 \\
& \textbf{X-GRPO} & \textbf{54.11} & \textbf{69.37} &
\textbf{1666.00} & \textbf{0.80} & \textbf{89.28} \\
\midrule
OneFlow-8B
& Initial & 33.10 & 60.68 & 1542.50 & 0.85 & 80.40 \\
& Joint GRPO & 33.98 & 61.77 & 1550.00 & 0.86 & 82.22 \\
& \textbf{X-GRPO} & \textbf{37.72} & \textbf{64.47} &
\textbf{1578.00} & \textbf{0.89} & \textbf{85.29} \\
\midrule
LLaDA2.0-Uni
& Initial & 50.10 & 68.10 & 1335.00 & 0.89 & 87.76 \\
& Joint GRPO & 51.29 & 69.02 & 1348.00 & 0.89 & 88.93 \\
& \textbf{X-GRPO} & \textbf{54.44} & \textbf{73.39} &
\textbf{1400.00} & \textbf{0.92} & \textbf{91.19} \\
\bottomrule
\end{tabular*}%

\end{table}

\textbf{Contribution of pretrained representations.}
Separate FLUX initialization controls show that a frozen
pretrained backbone achieves 31.04/35.02 on MMMU/MathVista,
compared with 9.44/6.67 for a frozen randomly initialized
backbone.

\section{Results on OCR and Complex Image Understanding}
\label{sec:ocr_complex}

\paragraph{OCRBenchV2.}
To assess robustness on text-rich visual inputs, we evaluate UniFlux on
OCRBenchV2~\citep{fu2026ocrbench}, which covers recognition, referring,
spotting, extraction, parsing, calculation, understanding, and reasoning.
As shown in Table~\ref{tab:ocrbenchv2}, UniFlux achieves the strongest
aggregate performance among the compared models, with an average score
of 56.8. It improves over MammothModa2 and obtains the best result in six of the eight
categories: recognition, referring, extraction, parsing, calculation, and
reasoning. Gemini Pro remains strongest on spotting, while MammothModa2
leads on understanding; nevertheless, the consistently high performance
of UniFlux across low-level text perception and higher-level semantic
reasoning yields the best overall score. This result is consistent with
our hypothesis that the scene-text prior inherited from the pretrained
FLUX backbone can be exposed for discriminative text understanding once
its MM-DiT text stream is adapted for language decoding.

\begin{table*}[t]
    \centering
    \caption{
        Results on OCRBenchV2.
        Recog., Ref., Spot., Extr., Pars., Calc., Und., and Reas. denote
        recognition, referring, spotting, extraction, parsing, calculation,
        understanding, and reasoning, respectively.
        All metrics are higher-is-better; best values are in bold.
    }
    \label{tab:ocrbenchv2}
    \footnotesize
    \setlength{\tabcolsep}{3pt}
    \renewcommand{\arraystretch}{1.08}
    \begin{tabular*}{\linewidth}{@{\extracolsep{\fill}}lccccccccc@{}}
        \toprule
        \textbf{Method}
        & \textbf{Recog.}
        & \textbf{Ref.}
        & \textbf{Spot.}
        & \textbf{Extr.}
        & \textbf{Pars.}
        & \textbf{Calc.}
        & \textbf{Und.}
        & \textbf{Reas.}
        & \textbf{Avg.} \\
        \midrule

        Qwen2.5-VL-7B~\citep{wang2024qwen2vl}
        & 68.8 & 25.7 & 1.2 & 80.2 & 30.4 & 38.2 & 73.2 & 56.2 & 46.7 \\

        Gemini Pro~\citep{gemini31pro2026}
        & 61.2 & 39.5 & \textbf{13.5} & 79.3 & 39.2 & 47.7 & 75.5 & 59.3 & 51.9 \\

        OmniGenV2~\citep{wu2025omnigen2}
        & 61.3 & 36.5 & 2.4 & 87.2 & 33.4 & 40.7 & 72.7 & 65.7 & 48.7 \\

        BAGEL~\citep{deng2025bagel}
        & 65.8 & 37.1 & 3.3 & 90.5 & 38.5 & 41.3 & 75.2 & 66.4 & 52.2 \\

        MammothModa2~\citep{shen2025mammothmoda2}
        & 68.2 & 39.5 & 11.4 & 92.2 & 39.1 & 50.2
        & \textbf{80.2} & 68.1 & 56.1 \\

        \midrule

        \textbf{UniFlux (Ours)}
        & \textbf{69.4}
        & \textbf{41.29}
        & 10.24
        & \textbf{93.43}
        & \textbf{41.64}
        & \textbf{51.21}
        & 79.33
        & \textbf{69.01}
        & \textbf{56.8} \\

        \bottomrule
    \end{tabular*}
\end{table*}

\begin{figure*}[t]
    \centering
    \includegraphics[width=0.99\textwidth]{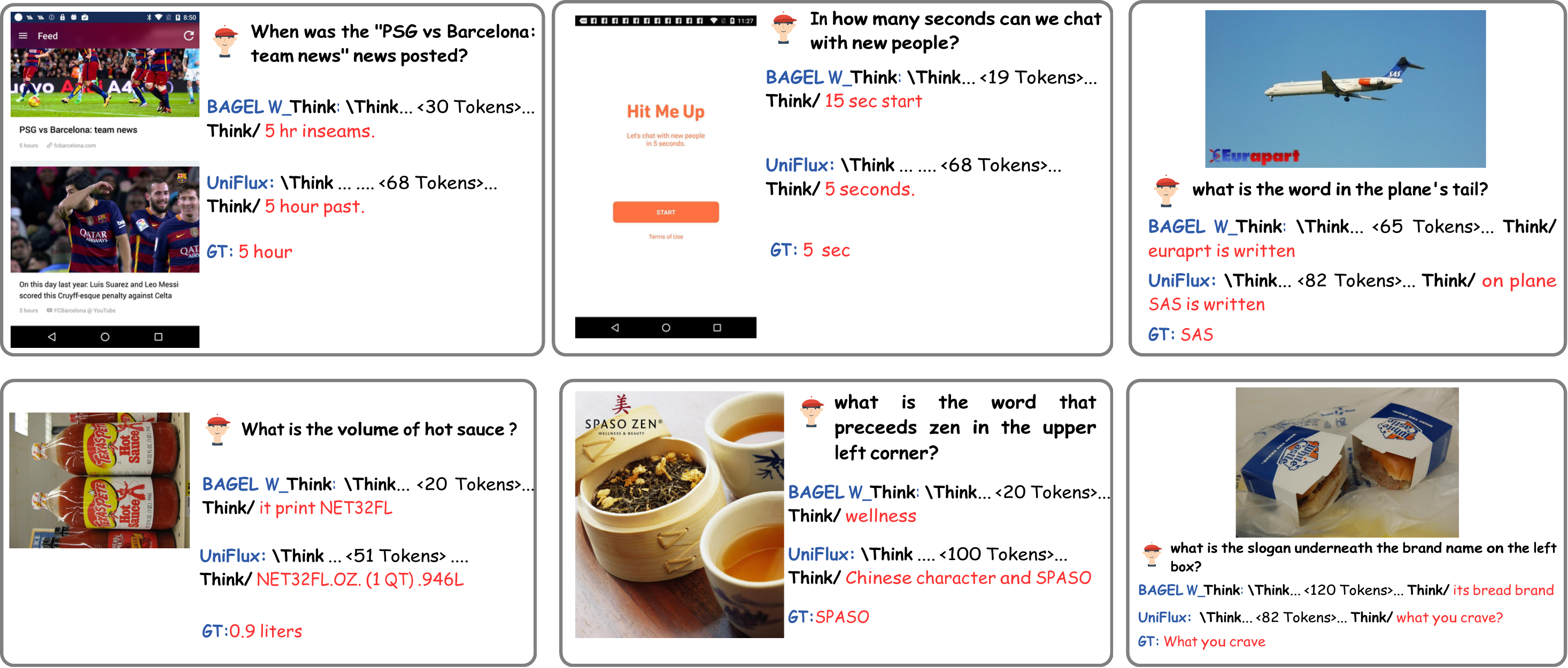}
    \caption{
        Qualitative OCRBenchV2 comparison.
        UniFlux correctly reads text from mobile interfaces, product
        labels, logos, and natural scenes, and subsequently performs
        the temporal or unit-level interpretation required by the
        question. BAGEL-Think often follows distractor text or produces
        an incomplete transcription.
    }
    \label{fig:ocrbenchv2_qual}
\end{figure*}

\paragraph{Qualitative OCR analysis.}
Figure~\ref{fig:ocrbenchv2_qual} compares UniFlux with BAGEL-Think on six OCRBenchV2 examples covering mobile interfaces, product labels, logos, and scene text. UniFlux correctly reads the text needed to answer each question: \texttt{5 hours}, \texttt{5 seconds}, \texttt{0.946 L}, \texttt{SAS}, \texttt{SPASO}, and \texttt{What you crave}. Answering these questions requires locating the relevant text, separating it from nearby distractors, and interpreting time expressions or measurement units where needed. In several examples, BAGEL-Think reports unrelated text or produces an incomplete or incorrect transcription. UniFlux more consistently selects the relevant text and interprets it in the context of the question.

\section{Detailed Text-to-Image Generation Results}
\label{app:detailed_generation}

We complement the aggregate generation results in the main paper
with category-wise evaluations on GenEval~\citep{ghosh2023geneval} and DPGBench~\citep{hu2024ella}. These
results characterize compositional prompt following and semantic
fidelity to dense descriptions, respectively, and identify the
strengths and remaining limitations of UniFlux with the
Flux 2-Klein~\citep{flux2klein} backbone.\looseness-1

\textbf{GenEval.}
Table~\ref{tab:geneval_detailed} reports results across six
compositional categories. UniFlux matches or improves upon the
pretrained Flux 2-Klein backbone in every category, with the
largest gains in position ($0.48\!\rightarrow\!0.76$) and
counting ($0.83\!\rightarrow\!0.95$), corresponding to
improvements of 28 and 12 percentage points, respectively.
Among the compared methods, UniFlux achieves the best counting
and color scores and ties for the best single-object and
two-object scores. However, its position and attribute-binding
scores remain below those of MammothModa2, indicating that
spatial composition and object-specific attribute assignment
remain areas for improvement.

\begin{table}[t]
    \centering
    \caption{Detailed GenEval results.
    Category-wise compositional prompt-following scores for the
    methods compared in the main paper. Higher is better in every
    column. Bold denotes the best score, including ties.}
    \label{tab:geneval_detailed}
    \footnotesize
    \setlength{\tabcolsep}{4pt}
    \renewcommand{\arraystretch}{1.12}
    \begin{tabular*}{\linewidth}{@{\extracolsep{\fill}}lcccccc@{}}
        \toprule
        Method
        & \shortstack{Single\\object}
        & \shortstack{Two\\objects}
        & Counting
        & Colors
        & Position
        & \shortstack{Attribute\\binding} \\
        \midrule
        Flux 2-Klein (9B)~\citep{flux2klein}
        & 0.97 & \textbf{0.98} & 0.83
        & 0.95 & 0.48 & 0.67 \\

        DanceGRPO~\citep{xue2025dancegrpo}
        & 0.98 & \textbf{0.98} & 0.89
        & 0.94 & 0.42 & 0.75 \\

        Flow-GRPO~\citep{liu2025flowgrpo}
        & 0.99 & 0.97 & 0.90
        & 0.95 & 0.72 & 0.78 \\

        MUDDIT~\citep{shi2025muddit}
        & 0.74 & 0.72 & 0.78
        & 0.77 & 0.42 & 0.56 \\

        FUDOKI~\citep{wang2026fudoki}
        & 0.98 & 0.95 & 0.73
        & 0.94 & 0.88 & 0.78 \\

        BAGEL~\citep{deng2025bagel}
        & 0.98 & 0.95 & 0.84
        & 0.95 & 0.78 & 0.77 \\

        MammothModa2~\cite{shen2025mammothmoda2}
        & \textbf{1.00} & 0.97 & 0.63
        & 0.89 & \textbf{0.90} & \textbf{0.82} \\
        \midrule
       \modelnamenc{} (Flux 2-Klein)
        & \textbf{1.00} & \textbf{0.98} & \textbf{0.95}
        & \textbf{0.97} & 0.76 & 0.75 \\
        \bottomrule
    \end{tabular*}%
    
\end{table}

\textbf{DPGBench.}
Table~\ref{tab:dpgbench_detailed} provides results across five
semantic categories. UniFlux improves upon the pretrained
backbone in all categories, with the largest gain in relation
fidelity ($82.78\!\rightarrow\!96.27$, $+13.49$ points).
It achieves the highest global and relation scores and ties
with BAGEL in the other category. Its relation score also
exceeds the strongest competing result, obtained by
MammothModa2, by 1.92 points. Entity and attribute scores
remain competitive but fall below the respective best results
of MammothModa2 and BAGEL. Together, category-wise
results show improved prompt following relative to the
pretrained generator, particularly for counting and
relational constraints.\looseness-1

\begin{table}[t]
    \centering
    \caption{Detailed DPGBench results.
    Category-wise semantic fidelity scores under dense textual
    descriptions. Higher is better in every column.
    Bold denotes the best score, including ties.}
    \label{tab:dpgbench_detailed}
    \footnotesize
    \setlength{\tabcolsep}{4pt}
    \renewcommand{\arraystretch}{1.12}
    \begin{tabular*}{\linewidth}{@{\extracolsep{\fill}}lccccc@{}}
        \toprule
        Method & Global & Entity & Attribute & Relation & Other \\
        \midrule
        Flux 2-Klein (9B)~\citep{flux2klein}
        & 80.11 & 82.42 & 81.98 & 82.78 & 81.21 \\

        DanceGRPO~\citep{xue2025dancegrpo}
        & 83.44 & 86.78 & 80.12 & 85.67 & 82.39 \\

        Flow-GRPO~\cite{liu2025flowgrpo}
        & 84.01 & 87.29 & 81.77 & 87.72 & 84.12 \\

        MUDDIT~\cite{shi2025muddit}
        & 84.78 & 79.88 & 75.57 & 84.23 & 78.77 \\

        FUDOKI~\citep{wang2026fudoki}
        & 80.55 & 89.73 & 88.05 & 93.66 & 78.00 \\

        BAGEL~\citep{deng2025bagel}
        & 89.42 & 91.43 & \textbf{90.42}
        & 92.34 & \textbf{88.78} \\

        MammothModa2~\citep{shen2025mammothmoda2}
        & 81.16 & \textbf{92.99} & 90.16 & 94.35 & 84.81 \\
        \midrule
       UniFlux (Flux 2-Klein)
        & \textbf{89.92} & 91.47 & 90.15
        & \textbf{96.27} & \textbf{88.78} \\
        \bottomrule
    \end{tabular*}%
    
\end{table}

\clearpage
\section{Additional Visual Comparison}

\subsection{Image-to-text-to-image consistency}
\label{app:cycle_consistency}
\Figtiit

Figure~\ref{fig:i2t_t2i_cycle} examines how the understanding and generation pathways communicate through a textual description. UniFlux first describes a source image and then uses the generated description as the prompt for image synthesis. Across the chart, scientific illustration, umbrella photograph, and chalkboard examples, the generated images retain salient semantic content, including the laboratory setting and the white umbrella with blue plumes. The cycle makes the information conveyed between the two modalities explicit: scene content expressed in the description can guide the reconstructed image. Fine-grained details can change, as seen in the chart's day--value associations and the chalkboard's mathematical notation, so these examples support qualitative semantic consistency without establishing exact numerical, symbolic, or pixel-level reconstruction.

\subsection{Evidence extraction and answerability.}\label{app:para_cot}
\begin{figure*}[p]
    \centering
    \includegraphics[
        width=\textwidth,
        height=0.80\textheight,
        keepaspectratio
    ]{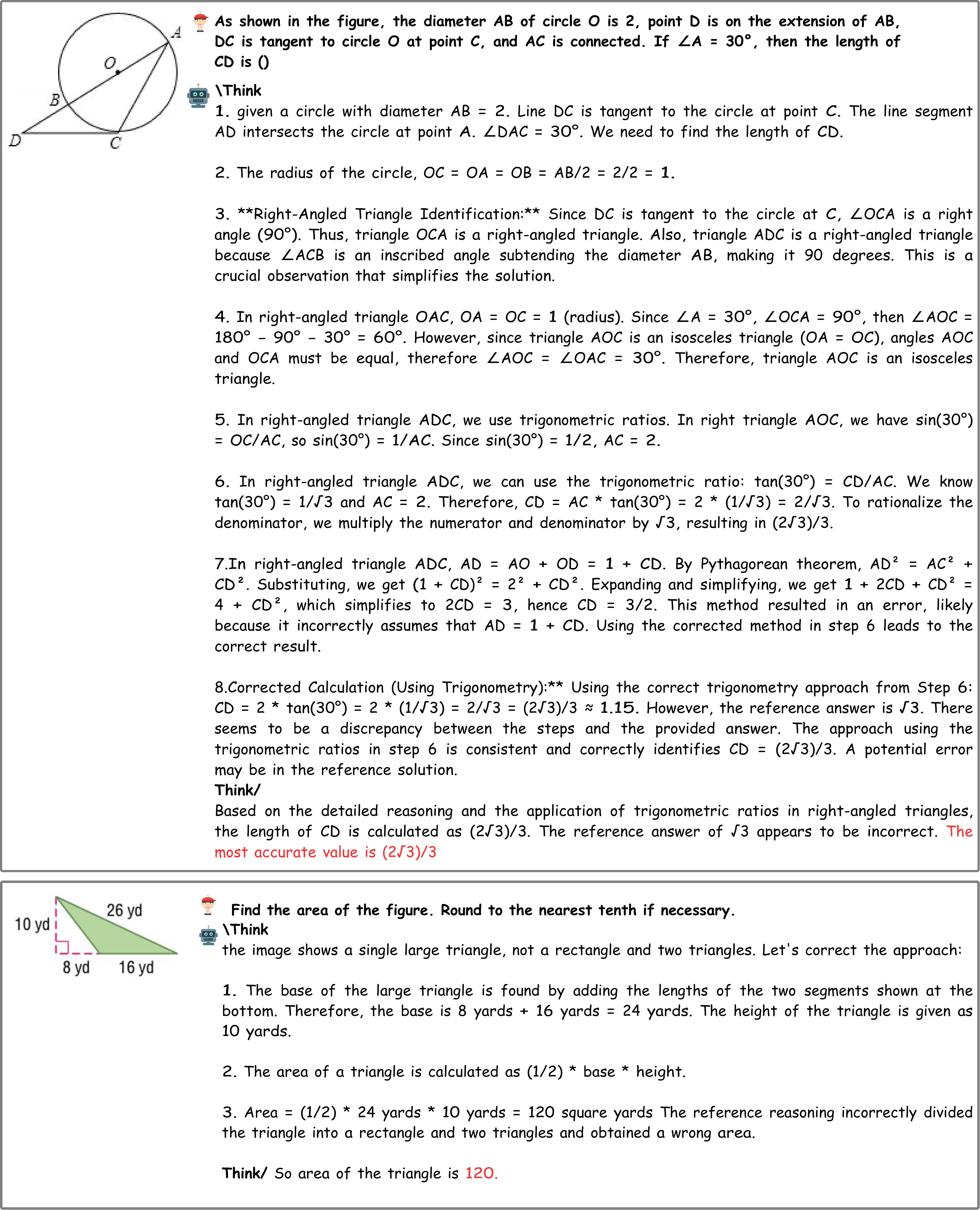}
    \caption{
        Qualitative reasoning on charts and infographics.
        Each example pairs a visual input and question with the
        generated reasoning trace and final response.
    }
    \label{fig:cot_evidence}
\end{figure*}

\begin{figure*}[p]
    \centering
    \includegraphics[
        width=\textwidth,
        height=0.80\textheight,
        keepaspectratio
    ]{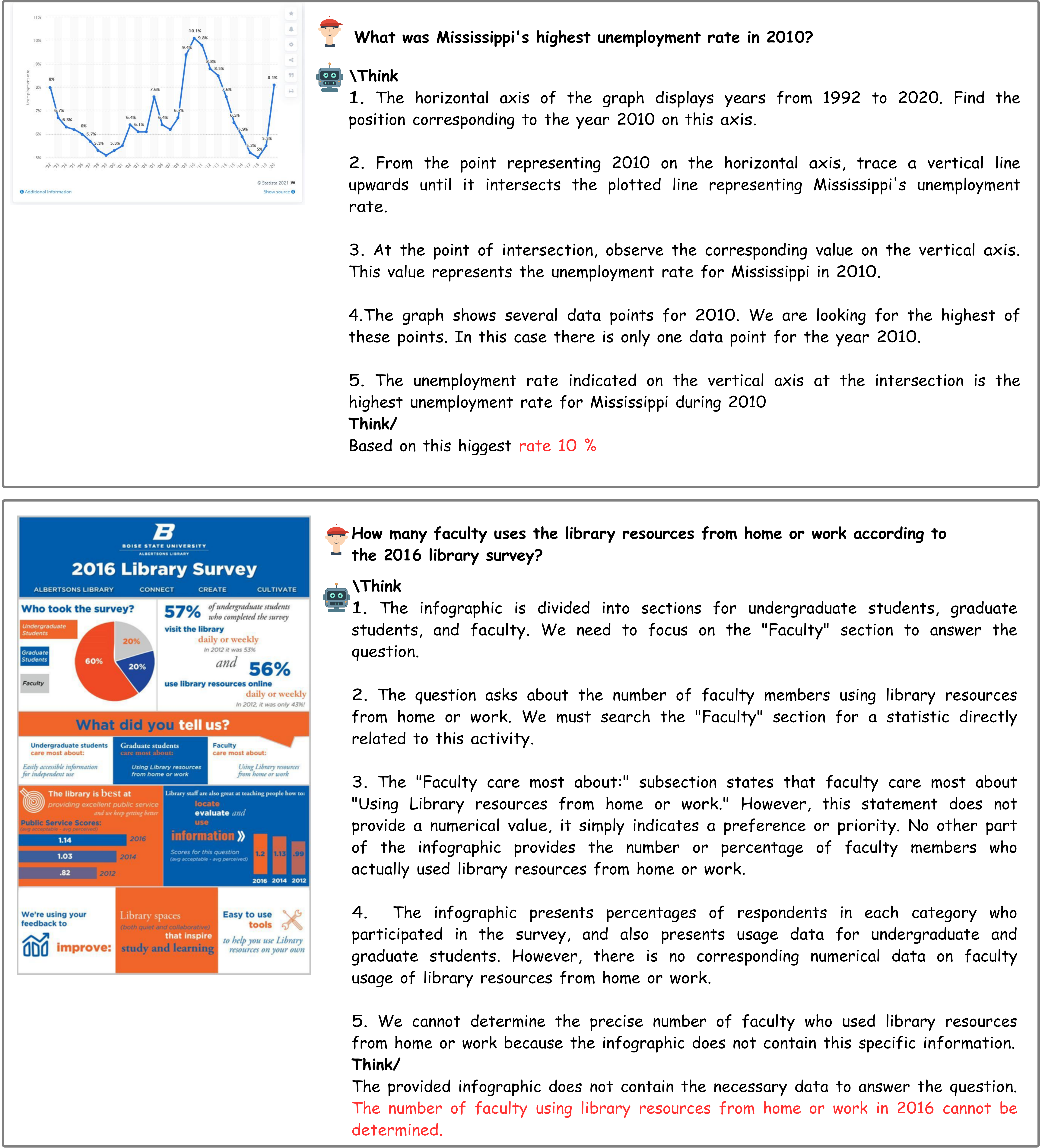}
    \caption{
        Qualitative reasoning on geometry questions.
    }
    \label{fig:cot_geometry}
\end{figure*}

Figure~\ref{fig:cot_evidence} examines the reasoning traces produced by
UniFlux on chart and infographic understanding.
In the chart example, the response describes locating the requested
year and mapping its position to the value axis, but reports
$10\%$ instead of the explicitly annotated $10.1\%$.
This illustrates that a plausible extraction procedure does not
necessarily preserve numerical precision.
In the infographic example, the response distinguishes a qualitative
statement about faculty priorities from a quantitative usage statistic.
It identifies that the requested count is unavailable and declines to
infer it from unrelated survey percentages.
Together, these examples illustrate the distinction between extracting
visible evidence and determining whether that evidence is sufficient
to answer the query. Figure~\ref{fig:cot_geometry} shows two math-based reasoning tasks. \modelnamenc{} is able to reason accurately and arrive at the correct answers, indicating that the T2I model has strong semantic understanding and can handle complex problems.~\looseness-1

\begin{figure*}[t]
    \centering
    \includegraphics[width=0.99\textwidth]{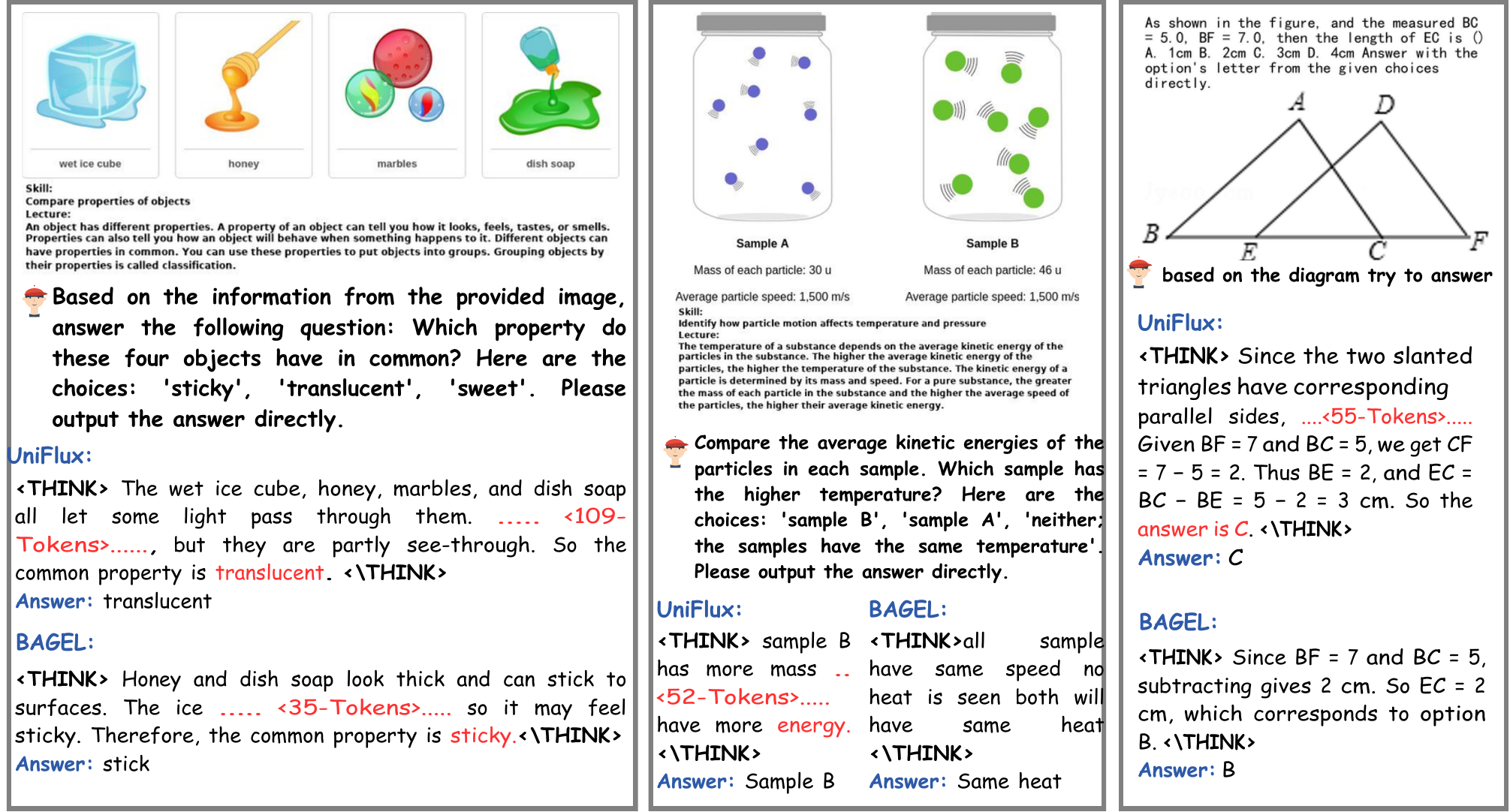}
    \caption{
        Qualitative comparison on complex image understanding.
        The examples probe multi-object attribute abstraction, physics
        reasoning, and diagram-based geometry. UniFlux preserves the
        relevant evidence across intermediate reasoning steps and answers
        all three examples correctly, whereas BAGEL-Think makes shortcut
        or incomplete deductions.\looseness-1
    }
    \label{fig:complex_understanding}
\end{figure*}

Figure~\ref{fig:complex_understanding} evaluates compositional visual reasoning, where the model must transform perceptual evidence into a structured intermediate state and propagate it across multiple inference steps. In the first example, UniFlux identifies \textit{translucency} as the invariant property shared by four visually distinct objects, whereas BAGEL-Think overweights the locally salient but non-universal attribute \textit{sticky}. In the particle example, UniFlux correctly binds the observed mass and speed , recognizing that equal velocity does not imply equal kinetic energy when the masses differ, and therefore selects \textit{sample B}. BAGEL-Think instead drops the mass term and incorrectly predicts equal energy. In the geometry example, UniFlux preserves segment identities and sequentially propagates the diagram constraints to obtain $CF=2$, $BE=2$, and finally $EC=3$, while BAGEL-Think prematurely treats the first subtraction as the target quantity. Thus, the advantage is not merely a longer reasoning trace, but higher reasoning-state fidelity: UniFlux maintains query-relevant entities, variable bindings, and relational constraints until the final prediction.

\FigAppendixMain

\begin{figure}[htbp]
    \centering
    \includegraphics[width=\linewidth, height=\dimexpr\textheight-5\baselineskip\relax, keepaspectratio]{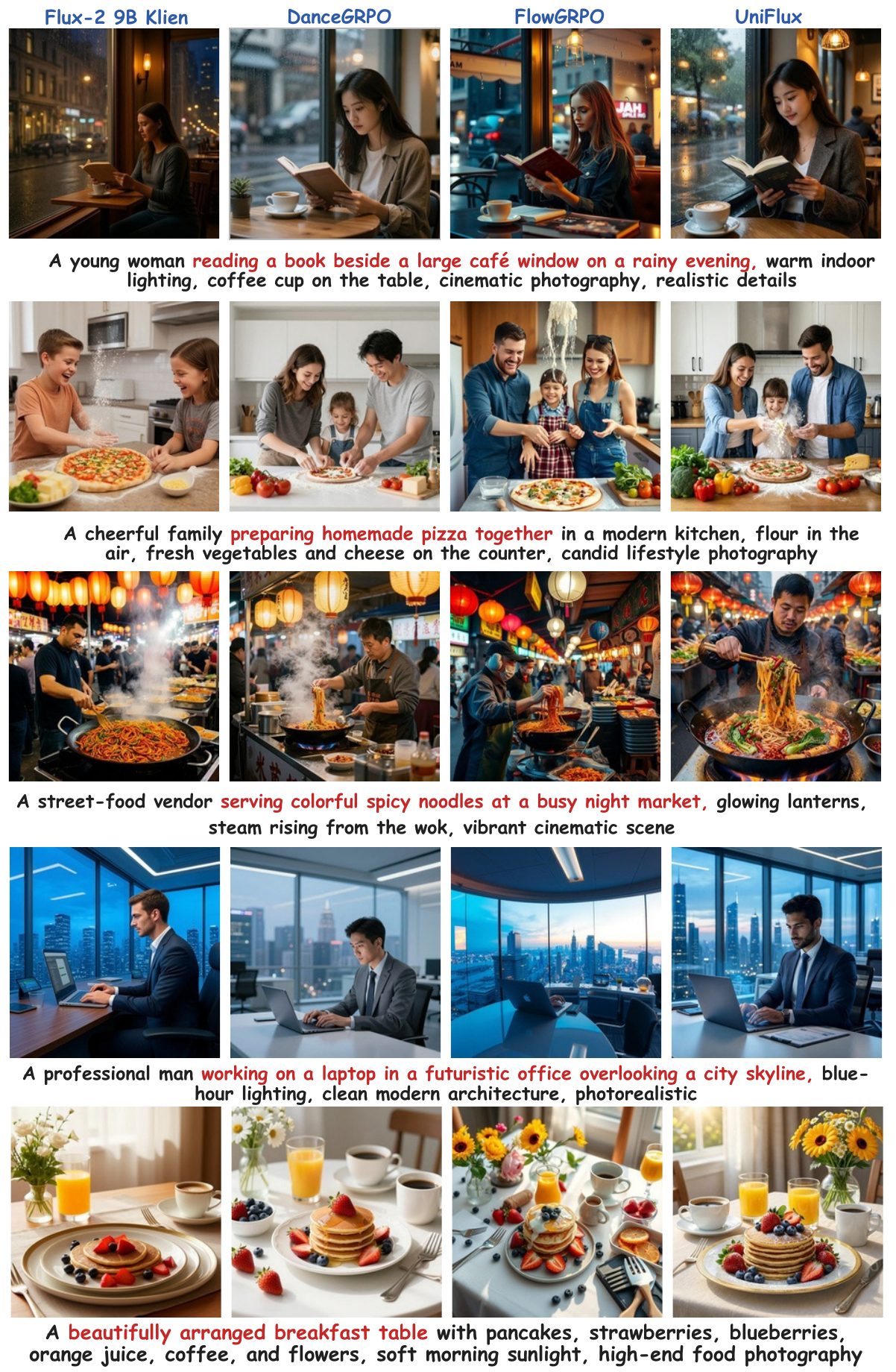}
    \caption{Qualitative comparison of prompt following and scene composition. Columns compare Flux-2 9B, DanceGRPO, FlowGRPO, and UniFlux using the same prompt for each row.}
    \label{fig:sv1_alb}
\end{figure}

\begin{figure}[htbp]
    \centering
    \includegraphics[width=\linewidth, height=\dimexpr\textheight-5\baselineskip\relax, keepaspectratio]{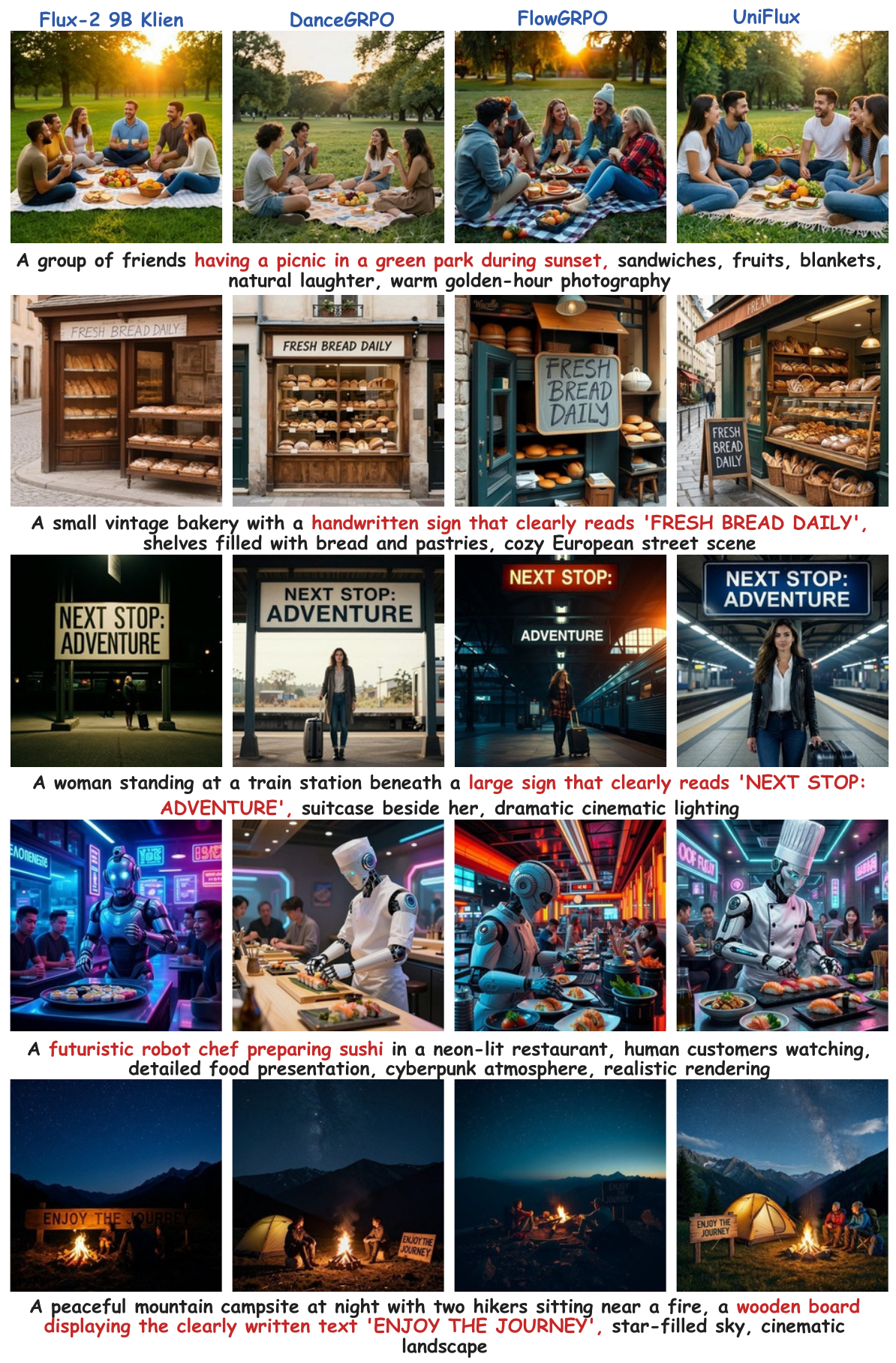}
    \caption{Qualitative comparison on multi-subject composition and scene-text generation.
Columns show Flux-2 9B, DanceGRPO, FlowGRPO, and UniFlux, with a shared prompt beneath each row.\looseness-1}
    \label{fig:sv2_alb}
\end{figure}

\subsection{Qualitative Comparison with Alignment Baselines.}\label{app:para_align} Figure~\ref{fig:sv1_alb} and Figure~\ref{fig:sv2_alb} presents additional qualitative
comparisons with Flux-2 9B, Flux-2 9B + DanceGRPO, and Flux-2 9B + FlowGRPO across prompts
involving human actions, multi-entity interactions, and fine-grained
scene attributes. \modelnamenc{} more consistently preserves the
principal subjects, requested actions, and environmental constraints,
including reading beside a rainy caf\'e window, jointly preparing
pizza, serving noodles in a crowded night market, and working in a
futuristic office overlooking a city skyline. It also retains the
dense object composition of the breakfast scene while maintaining
coherent spatial layouts and realistic appearance. In contrast,
competing methods occasionally omit required subjects, weaken
interactions, or underrepresent prompt-specific context.  Results
provide qualitative evidence that X-GRPO improves semantic
text--image alignment while retaining the perceptual quality of the
pretrained generator.

\end{document}